\pdfoutput=1
\documentclass[11pt,a4paper]{article}
\usepackage[margin=25mm]{geometry}
\usepackage[T1]{fontenc}
\usepackage{lmodern}
\usepackage{amsmath,amssymb,amsthm,mathtools,bm}
\usepackage{booktabs,array,tabularx}
\usepackage{tikz}
\usetikzlibrary{arrows.meta,positioning,fit,calc,backgrounds}
\usepackage{enumitem}
\usepackage[numbers,sort&compress]{natbib}

\usepackage[colorlinks=true,linkcolor=blue!45!black,citecolor=blue!45!black,urlcolor=blue!45!black]{hyperref}
\usepackage{microtype}
\usepackage{fancyhdr}

\setlist[enumerate]{leftmargin=2em,itemsep=2pt,topsep=4pt}
\setlist[itemize]{leftmargin=1.5em,itemsep=2pt,topsep=4pt}

\newtheorem{theorem}{Theorem}[section]
\newtheorem{lemma}[theorem]{Lemma}
\newtheorem{proposition}[theorem]{Proposition}
\newtheorem{corollary}[theorem]{Corollary}
\theoremstyle{definition}
\newtheorem{definition}[theorem]{Definition}
\theoremstyle{remark}
\newtheorem{remark}[theorem]{Remark}

\newcommand{\E}{\mathbb{E}}
\newcommand{\Prb}{\mathbb{P}}
\newcommand{\Var}{\operatorname{Var}}
\newcommand{\Cov}{\operatorname{Cov}}
\newcommand{\ket}[1]{\lvert #1\rangle}
\newcommand{\bra}[1]{\langle #1\rvert}
\newcommand{\norm}[1]{\lVert #1\rVert}
\newcommand{\ind}{\mathbf{1}}
\newcommand{\R}{\mathsf{R}}
\newcommand{\FAIL}{\mathsf{FAIL}}
\newcommand{\AM}{\mathsf{AnyMark}}
\newcommand{\Report}{\mathsf{Report}}
\newcommand{\wtO}{\widetilde{O}}
\newcommand{\oddceil}{\operatorname{oddceil}}
\newcommand{\poly}{\operatorname{poly}}

\numberwithin{equation}{section}

\title{Quantum Search-Assisted Sampled Attention:\\
Paid Classical Access, Batched Coherent Evaluation, and Complexity Bounds}
\author{Xin Li}
\date{}

\begin{document}
\maketitle
\thispagestyle{plain}

\begin{abstract}
Causal self-attention over a sequence of length $n$ with head dimension $h$ involves $n(n+1)/2$ admissible query--key pairs, requiring $\Theta(n^2 h)$ scalar multiply-adds for exact pairwise evaluation. We present a quantum search-assisted algorithm under a paid classical-access model (without free QRAM) that approximates both the full classical forward output and the three classical local backward gradient arrays $(dQ, dK, dV)$ of a single causal attention head. We construct forward and local backward randomized estimators that avoid cross-query bias accumulation on shared keys, together with a complete quantum reporting protocol that charges all data loading, reversible routing, uncomputation, normalization, and classical aggregation. Across up to $\nu$ invocations with joint failure budget $\delta$, we prove explicit accuracy and work--space bounds: for fixed head dimensions, input norm scales, and tolerances, when the block width $t$ satisfies that $n/t$, the working word length $\beta_{\rm w}$, and $\log(2\nu/\delta)$ are at most polylogarithmic in $n$, single-head logical work is $\wtO(n^{3/2})$, logical quantum depth is $\wtO(\sqrt{n})$, and peak logical quantum space is $\wtO(t)$.
\end{abstract}

\section{Introduction}\label{sec:intro}

Long-context training of language models requires capturing dependencies across tens or hundreds of thousands of tokens within a single training example, as demanded by multi-document question answering and repository-level code completion~\cite{longbench2024}. For instance, pretraining the 405B Llama~3 model required roughly $3.8\times 10^{25}$ floating-point operations and extended the context window across six stages from 8K to 128K tokens, deferring long sequences to late pretraining largely because self-attention scales quadratically with sequence length~\cite{llama2024}.

This quadratic bottleneck arises directly from causal attention~\cite{vaswani2017}. A sequence of length $n$ has $n(n+1)/2$ admissible query--key pairs $(i,j)$ with $1 \le j \le i \le n$. With fixed model width and fixed batch size (in sequences), linear projections and feed-forward layers scale linearly in $n$, whereas computing attention scores and aggregating value vectors scale as $n^2$~\cite{megatron2021}. Doubling the context window from $n$ to $2n$ therefore quadruples these pairwise attention operations per sequence and steadily increases their share of total layer compute.

Existing exact, classical-approximate, and quantum approaches each leave an open gap for this problem:
\begin{enumerate}
\item \emph{Exact methods retain quadratic interaction counts.} IO-aware and distributed exact algorithms---such as FlashAttention, which tiles on-chip computation and recomputes scores during backpropagation~\cite{dao2022}, and Ring Attention, which overlaps inter-device communication with local block work~\cite{ring2023}---reduce memory traffic and enable longer windows, but still evaluate all $n(n+1)/2$ admissible pairs.
\item \emph{Score-dependent classical sampling faces both a discovery bottleneck and a backward bias barrier.} Classical approximate algorithms reduce operations under specific assumptions or targets: KDEformer approximates forward outputs in spectral norm via kernel density estimation~\cite{zandieh2023}; Alman and Song give near-linear forward and single-layer gradient algorithms when entry magnitudes are bounded (e.g., $n^{1+o(1)}$ time when dimension is $O(\log n)$ and entry magnitudes are $o(\sqrt{\log n})$)~\cite{alman2023,alman2024}; and SUS Backprop randomly retains attention-weighted backward paths~\cite{pankov2025}. Yet whenever inclusion probabilities depend on attention scores, \emph{discovering} which keys are selected itself requires inspecting queries and keys ($\Theta(n^2 h)$ multiply-adds by pairwise evaluation). Moreover, on the statistical side, directly reusing a self-normalized forward ratio in backpropagation can accumulate same-sign $O(1/r)$ bias across queries sharing a heavy key, violating global Frobenius accuracy unless the per-row sample budget grows as $\sqrt{n}$.
\item \emph{Existing quantum attention algorithms target different outputs or access models.} Prior quantum attention methods construct sparse attention matrices via Grover search~\cite{guo2026} or build quantum data structures in a row-query model to approximate individual forward rows on demand~\cite{song2026}. By contrast, a classical Transformer training step requires the \emph{full classical output} of an attention head---all $n$ forward vectors together with the three classical gradient arrays $(dQ, dK, dV)$---and a fair complexity analysis must pay explicitly for classical data loading, reversible routing, uncomputation, normalization, index enumeration, and classical aggregation rather than assuming free quantum random access memory (QRAM).
\end{enumerate}
This leaves a concrete mathematical question: \emph{Given classical inputs $(Q,K,V,G)$ and no free QRAM, can we simultaneously control the accuracy of full classical forward and local backward attention outputs while reducing total logical work below quadratic in $n$?}

In this paper, we answer this question constructively by designing and analyzing a complete quantum search-assisted algorithm for single-head causal attention under a paid classical-access model. Our construction consists of three tightly coupled parts:
\begin{enumerate}
\item \emph{Unbiased-by-design backward estimation and explicit sample caps (Section~\ref{sec:estimators}).} We combine a self-normalized Horvitz--Thompson forward estimator with a local backward estimator built from a fixed-depth geometric-series reciprocal correction, two independent data masks per candidate, and whole-head median-distance selection. We prove an explicit counterexample (Proposition~\ref{prop:bias}) showing why naive self-normalized backpropagation fails on a shared heavy key, and we derive explicit sufficient sampling budgets, finite-independence hash parameters, and a uniform high-probability cap $s$ on the number of distinct marked keys per row (Propositions~\ref{prop:forward} and~\ref{prop:backward}, Lemmas~\ref{lem:chain} and~\ref{lem:counts}).
\item \emph{Paid batched coherent access and shuffled-block reporting (Sections~\ref{sec:coherent}--\ref{sec:search}).} We organize $t$ parallel query lanes over a shared $t$-key block via reversible sorting-and-propagation coordinate lookup (Subroutine~1, Lemma~\ref{lem:lookup}) and clean-boundary predicate evaluation (Subroutine~2, Lemma~\ref{lem:clean}), guaranteeing that shared ancillas return to $\ket{0}$ at every boundary and preserve product states across lanes. Row normalizers are estimated blockwise using bounded-time maximum finding and locally controlled amplitude estimation (Subroutine~3, Proposition~\ref{prop:normal}). A fresh uniform permutation of the padded key table then gives every block the exact same hypergeometric load marginal (Lemma~\ref{lem:shuffle}), enabling adaptive dyadic Grover reporting of all marked key indices with bounded per-block load (Subroutine~4, Proposition~\ref{prop:report}).
\item \emph{End-to-end accuracy and work--space guarantees (Section~\ref{sec:theorems}).} Theorem~\ref{thm:accuracy} integrates all six failure sources (normalization, row-count cap, permutation load/timeout, adaptive false negatives, forward error, and backward majority concentration) together with finite-precision rounding (Lemma~\ref{lem:finite}) across up to $\nu$ invocations under a single failure budget $\delta$. Corollary~\ref{cor:regimes} derives explicit work--space tradeoffs: for fixed head dimensions, input norm scales, and tolerances---with $n/t$, working word length $\beta_{\rm w}$, and $\log(2\nu/\delta)$ at most polylogarithmic in $n$---single-head logical work is $\wtO(n^{3/2})$, logical quantum depth is $\wtO(\sqrt{n})$, and peak logical quantum space is $\wtO(t)$.
\end{enumerate}
All definitions, intermediate lemmas, propositions, and main theorems are stated self-containedly in Sections~\ref{sec:model}--\ref{sec:theorems}; full proofs are deferred to Appendices~\ref{app:stats}--\ref{app:failure}, and Section~\ref{sec:discussion} delineates the exact boundaries relative to classical baselines and end-to-end training.

\section[Problem and Model]{Problem Formulation and Computational Model}\label{sec:model}

For any positive integer $m$, write $[m] = \{1,\ldots,m\}$. We denote the Euclidean norm of a vector by $\norm{\cdot}$ and the Frobenius norm of a matrix by $\norm{\cdot}_F$. For a triple of gradient arrays $T = (T_Q, T_K, T_V) \in \mathbb{R}^{n\times h} \times \mathbb{R}^{n\times h} \times \mathbb{R}^{n\times v}$, we define the direct-sum Frobenius norm
\[
 \norm{T}_{\oplus F} := \sqrt{\norm{T_Q}_F^2 + \norm{T_K}_F^2 + \norm{T_V}_F^2}.
\]
For a vector-valued random variable $X$ in a finite-dimensional Euclidean space, we write $\Var(X) := \E\norm{X - \E X}^2$.

\subsection{Finite-Precision Causal Attention Task}

\begin{definition}[Finite-precision causal attention targets]\label{def:task}
Let $n \ge 1$ be the sequence length, $h \ge 1$ the query--key head dimension, and $v \ge 1$ the value dimension. Let $Q, K \in \mathbb{R}^{n\times h}$ and $V, G \in \mathbb{R}^{n\times v}$ be classical arrays whose rows are written as column vectors $q_i, K_j \in \mathbb{R}^h$ and $V_j, G_i \in \mathbb{R}^v$ for $i,j \in [n]$. Let $\beta \ge 1$ be a bit-width upper bound for representing a single input coordinate, a finite-precision score $s_{ij}$, or a finite-precision weight $w_{ij}^\beta \ge 0$ computed deterministically from $(q_i, K_j)$ under the model's numerical format, with $w_{ij}^\beta = 0$ for $j > i$. Assume that every row has strictly positive total weight $Z_i^\beta := \sum_{j=1}^n w_{ij}^\beta > 0$, and define the finite attention distribution $p_{ij}^\beta := w_{ij}^\beta / Z_i^\beta$.

Set $c_{ij} := G_i^\top V_j$ and $\bar c_i := \sum_{j=1}^n p_{ij}^\beta c_{ij}$. The \emph{forward target} $Y^\beta \in \mathbb{R}^{n\times v}$ and \emph{local backward target} $T_B^\beta = (dQ, dK, dV)$ are defined by substituting $p_i^\beta$ into the standard softmax forward and vector--Jacobian product (VJP) formulas:
\begin{align}\label{eq:vjp}
 Y_i^\beta &= \sum_{j=1}^n p_{ij}^\beta V_j, &
 dQ_i &= \frac{1}{\sqrt{h}} \sum_{j=1}^n p_{ij}^\beta (c_{ij} - \bar c_i) K_j, \\
 dK_j &= \frac{1}{\sqrt{h}} \sum_{i=1}^n p_{ij}^\beta (c_{ij} - \bar c_i) q_i, &
 dV_j &= \sum_{i=1}^n p_{ij}^\beta G_i. \notag
\end{align}
Fix reference centers $k_0 \in \mathbb{R}^h$ and $v_0 \in \mathbb{R}^v$. Define the per-row value radius $R_i := \max_{j \le i} \norm{V_j - v_0}$, the global input radii
\[
 k_* := \max_{j \in [n]} \norm{K_j - k_0}, \qquad
 v_* := \max_{j \in [n]} \norm{V_j - v_0}, \qquad
 q_* := \max_{i \in [n]} \norm{q_i},
\]
and the backward error scale
\begin{equation}\label{eq:Astar}
 A_* := \sqrt{2 + \frac{64 v_*^2 k_*^2 + 32 v_*^2 q_*^2}{h}}.
\end{equation}
Given accuracy parameters $\varepsilon_F, \varepsilon_B \in (0,1]$, the approximation goal is to produce classical outputs $\widehat Y \in \mathbb{R}^{n\times v}$ and $\widehat T_B = (\widehat{dQ}, \widehat{dK}, \widehat{dV})$ satisfying
\begin{equation}\label{eq:accuracy}
 \norm{\widehat Y_i - Y_i^\beta} \le \varepsilon_F R_i \quad (1 \le i \le n),
 \qquad
 \norm{\widehat T_B - T_B^\beta}_{\oplus F} \le \varepsilon_B A_* \norm{G}_F.
\end{equation}
\end{definition}

All four quantities in~\eqref{eq:vjp} can be written as expectations under $p_i^\beta$. For a fixed row $i$, let $J_i \in [i]$ be a random index with law $p_i^\beta$. Then $\E[f_{J_i}] = \sum_{\ell=1}^n p_{i\ell}^\beta f_\ell$ for any scalar- or vector-valued feature $f$: taking $f_\ell = V_\ell$ gives $Y_i^\beta$, taking $f_\ell = (c_{i\ell} - \bar c_i) K_\ell / \sqrt{h}$ gives $dQ_i$, and taking $f_\ell = \ind\{\ell = j\}(c_{i\ell} - \bar c_i) q_i / \sqrt{h}$ or $f_\ell = \ind\{\ell = j\} G_i$ and summing over $i$ yields $dK_j$ and $dV_j$, respectively.

\begin{remark}[Target semantics and invocation order]\label{rem:target}
Two clarifications fix the exact meaning of Definition~\ref{def:task}:
\begin{enumerate}
\item \emph{Finite algebraic target.} The backward target $T_B^\beta$ is the dense local VJP obtained by evaluating the softmax gradient expressions at the finite-precision weights $p_{ij}^\beta$; it is neither the exact automatic derivative of the randomized forward procedure nor automatically equated to unquantized real-valued softmax. Bridging from $Y^\beta, T_B^\beta$ to unquantized softmax requires an additional deterministic input-approximation bound specific to the chosen score and exponential implementation, which can be subtracted from the target tolerances before invoking Theorem~\ref{thm:accuracy}.
\item \emph{Fixed-input versus cached-forward invocation.} Our main theorem covers both a standalone call in which $(Q,K,V,G)$ are all fixed beforehand and a training-step interface in which the layer first outputs $\widehat Y$ using only forward samples and caches the backward sampling records until downstream layers supply $G$, provided that the computation producing $G$ is independent of the backward sampling seeds of this head.
\end{enumerate}
\end{remark}

\subsection{Paid Classical Access and Resource Accounting}\label{sec:accounting}

\begin{figure}[tbp]
\centering
\begin{tikzpicture}[>=Latex,font=\small,
 box/.style={draw,align=center,text width=5.6cm,minimum height=1.12cm,
             inner sep=4pt},
 flow/.style={->,line width=.65pt}]
\node at (0,1.18) {\bfseries Classical Host (CPU/GPU \& Memory)};
\node at (7.60,1.18) {\bfseries Quantum Processor (QPU)};
\node[box] (in) at (0,0) {Store classical inputs $Q,K,V$\\Stream queries and keys in original order};
\node[box] (norm) at (7.60,0) {Subroutine~3 on original key blocks:\\find block maxima, estimate relative sums};
\node[box] (cpu) at (0,-2.35) {Merge block estimates into $Z_i^{(0)}$\\Fix hash seeds; uniformly permute keys};
\node[box] (search) at (7.60,-2.35) {Search block by block:\\coherent lookup and predicate evaluation};
\node[box] (post) at (0,-4.45) {Verify candidates via original IDs\\Update search intervals; record hits};
\node[box] (index) at (7.60,-4.45) {Reset shared ancilla, measure address\\Return local block index $x$};
\node[box] (out) at (0,-6.40) {Fetch $K_j,V_j$ to compute $\widehat Y$\\Once $G$ arrives, aggregate $(\widehat{dQ},\widehat{dK},\widehat{dV})$};
\draw[flow] (in.east)--node[above,font=\footnotesize]{$Q,K$} (norm.west);
\draw[flow] (norm.south) -- (7.60,-1.18) -- node[above,font=\footnotesize,yshift=1pt]{block estimates} (0,-1.18) -- (cpu.north);
\draw[flow] (cpu.east)--(search.west);
\draw[flow] (search.south)--(index.north);
\draw[flow] (index.west)--(post.east);
\draw[flow] (post.north east) -- (3.35,-3.42) |- (search.south west);
\draw[flow] (post.south)--(out.north);
\end{tikzpicture}
\caption{Data flow between the classical host and the quantum processor. The QPU returns blockwise normalization estimates and measured local candidate addresses $x$. The classical host merges normalizers, verifies each candidate using its original key index $j_b(x)$, updates dyadic search intervals, and performs all vector aggregations for $\widehat Y$ and $(\widehat{dQ},\widehat{dK},\widehat{dV})$. The arrays $V$ and $G$ remain entirely on the classical side.}
\label{fig:architecture}
\end{figure}
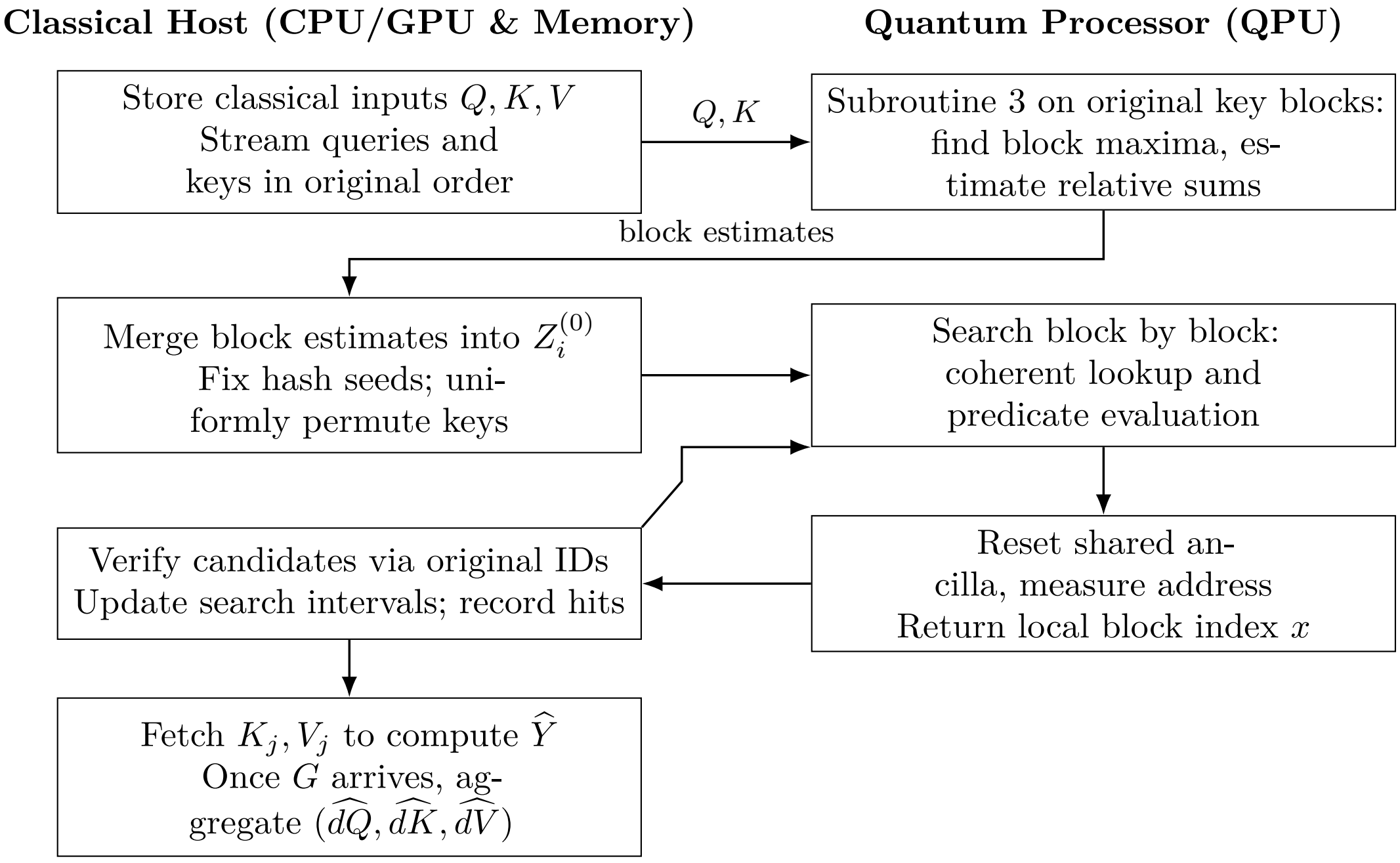

The classical host stores $Q, K, V, G$ in standard random-access memory and interacts with a logical quantum processor (QPU); see Figure~\ref{fig:architecture}. We do not assume free QRAM. Every injection of a classical word into a quantum register, every reversible routing and arithmetic gate, every uncomputation step, and every classical bit operation is counted in total logical work $W$.

Let $\beta_{\rm w}$ denote the maximum working arithmetic word length used during a head invocation, including intermediate guard bits for fixed-point or floating-point rounding and integer-product comparisons (analyzed explicitly in Appendix~\ref{app:numeric}). Classical coordinates and original key indices use $w = O(\beta + \log(2n))$ bits, with $\beta_{\rm w} \ge w \ge \lceil \log_2(2n)\rceil$. All classical and reversible arithmetic operations are charged according to the actual bit widths of their operands, at cost $\poly(\beta_{\rm w})$. The logical circuit model permits the wire connectivity required by bitonic sorting networks on $2t$ packets, parallel batch injection of $t$ classical words per step, and ideal single- and two-qubit logical gates (including exact phase rotations for amplitude estimation).

We track four per-invocation resource quantities:
\begin{itemize}
\item \emph{Total logical work} $W$: sum of all classical bit operations, host--QPU word transfers, and quantum logic gates for one head invocation.
\item \emph{Logical quantum depth} $D^Q$: number of parallel quantum gate layers executed during one head invocation. (This measures quantum circuit depth and does not include serial classical control, measurement latency, or physical communication wall-clock time.)
\item \emph{Peak logical quantum space}: maximum number of concurrently active logical qubits.
\item \emph{Classical bit space}: classical memory bits retained by the host across the invocation.
\end{itemize}
Across up to $\nu \ge 1$ declared head invocations sharing a joint failure probability budget $\delta \in (0,1)$, per-call work adds across invocations, and quantum depth adds when invocations run serially. Writing $\varepsilon := \min\{\varepsilon_F, \varepsilon_B\}$, we use $\wtO(\cdot)$ solely to suppress polynomial factors in $\log(2n)$, $\log(2\nu/\delta)$, and $\log(2/\varepsilon)$; dependences on $h$, $v$, $\varepsilon^{-1}$, $t$, and $\poly(\beta_{\rm w})$ are always kept explicit.

\section[Statistical Estimators]{Statistical Estimators for Forward and Local Backward}\label{sec:estimators}

This section defines the randomized estimators for $Y^\beta$ and $T_B^\beta$ and states their concentration and sample-size guarantees for generic statistical tolerances $\tilde\varepsilon_F, \tilde\varepsilon_B \in (0,1]$. In Section~\ref{sec:theorems}, we instantiate $\tilde\varepsilon_F = \varepsilon_F/2$ and $\tilde\varepsilon_B = \varepsilon_B/2$ so that half of each final tolerance accommodates finite-precision arithmetic rounding.

\subsection{One-Sided Normalization and Discrete PPS Sampling}

Suppose that for each row $i \in [n]$, a normalization estimate $\widehat Z_i$ satisfies $\frac{2}{3} Z_i^\beta \le \widehat Z_i \le \frac{4}{3} Z_i^\beta$ (established with high probability in Section~\ref{sec:normal}). Setting $Z_i^{(0)} := \frac{3}{2} \widehat Z_i$ yields the one-sided normalization interface
\begin{equation}\label{eq:normal}
 Z_i^\beta \le Z_i^{(0)} \le 2 Z_i^\beta, \qquad
 b_{ij} := \frac{w_{ij}^\beta}{Z_i^{(0)}}, \qquad
 \alpha_i := \sum_{j=1}^n b_{ij} = \frac{Z_i^\beta}{Z_i^{(0)}} \in \left[\tfrac{1}{2}, 1\right].
\end{equation}
Given $(q_i, K_j)$ and $Z_i^{(0)}$, the scaled weight $b_{ij} = \alpha_i p_{ij}^\beta$ can be evaluated locally without knowing $\alpha_i$.

\begin{definition}[Discrete PPS sampling and Horvitz--Thompson weights]\label{def:pps}
Let $b_H \ge 1$ be the hash bit length and $k \ge 2$ the hash independence order. For a fixed row $i \in [n]$, each sampling step (called a \emph{role} $\xi$) carries an integer budget $a_\xi \ge 1$ and an independent random polynomial seed over $\mathbb{F}_{2^{b_H}}$ of degree at most $k-1$, defining a $k$-wise independent hash $H_{i,\xi} \colon [n] \to \{0,\ldots,2^{b_H}-1\}$ with uniform marginals. The integer threshold, membership indicator, actual inclusion probability, and Horvitz--Thompson (HT) weight for key $j \in [n]$ are
\begin{equation}\label{eq:pps}
 T_{ij}^\xi := \left\lceil 2^{b_H} \min\{1, a_\xi b_{ij}\} \right\rceil, \quad
 F_{ij}^\xi := \ind\{H_{i,\xi}(j) < T_{ij}^\xi\}, \quad
 \pi_{ij}^\xi := 2^{-b_H} T_{ij}^\xi,
\end{equation}
and
\[
 A_{ij}^\xi :=
 \begin{cases}
  F_{ij}^\xi b_{ij} / \pi_{ij}^\xi, & w_{ij}^\beta > 0, \\
  0, & w_{ij}^\beta = 0.
 \end{cases}
\]
Note that $T_{ij}^\xi = 0$ whenever $w_{ij}^\beta = 0$ (never selected), and $T_{ij}^\xi = 2^{b_H}$ whenever $a_\xi b_{ij} \ge 1$ (deterministically selected with $\pi_{ij}^\xi = 1$ and $A_{ij}^\xi = b_{ij}$). Let $\Omega_i := \{j \in [n] : \exists \xi,\, F_{ij}^\xi = 1\}$ denote the union of keys selected by at least one role of row $i$.
\end{definition}

Conditioned on the inputs, $Z_i^{(0)}$, and any feature values $f_j$ fixed prior to drawing the seed for role $\xi$, Definition~\ref{def:pps} yields the unbiased identity
\[
 \E\!\left[\sum_{j=1}^n A_{ij}^\xi f_j\right] = \sum_{j=1}^n b_{ij} f_j = \alpha_i \E[f_{J_i}].
\]

\subsection{Self-Normalized Forward Estimator and Backward Bias Barrier}

Using a single forward role $\xi = F$ with budget $r_F$ per row, we estimate $\alpha_i$ by $\sum_j A_{ij}^F$ and $\alpha_i(Y_i^\beta - v_0)$ by $\sum_j A_{ij}^F (V_j - v_0)$, forming the self-normalized ratio
\begin{equation}\label{eq:forward}
 \widehat Y_i :=
 \begin{cases}
  v_0 + \dfrac{\sum_{j=1}^n A_{ij}^F (V_j - v_0)}{\sum_{j=1}^n A_{ij}^F}, & \sum_{j=1}^n A_{ij}^F > 0, \\
  v_0, & \sum_{j=1}^n A_{ij}^F = 0.
 \end{cases}
\end{equation}
Because every selected key carries a strictly positive HT weight, the denominator vanishes if and only if the forward role selects no keys.

\begin{proposition}[Forward row-wise concentration]\label{prop:forward}
Fix $\tilde\varepsilon_F \in (0,1]$, $\nu \ge 1$, and $\delta \in (0,1)$. Let $\ell_0 := \lceil \log_4(8\nu n/\delta)\rceil$, $r_F := \lceil 112 \ell_0 (1+\tilde\varepsilon_F)^2 / \tilde\varepsilon_F^2 \rceil$, and $k := 2\ell_0$. Conditioned on any realization of inputs and normalizers satisfying~\eqref{eq:normal} across up to $\nu$ calls, the probability that~\eqref{eq:forward} fails $\norm{\widehat Y_i - Y_i^\beta} \le \tilde\varepsilon_F R_i$ for at least one real row $i \in [n]$ in at least one call is at most $\delta/4$.
\end{proposition}

The proof is given in Appendix~\ref{app:stats} (Section~\ref{app:forward_proof}). One might ask whether the same self-normalized ratio can be reused to estimate the backward gradients in~\eqref{eq:vjp}. The answer is negative: while the $O(1/r)$ ratio bias of a self-normalized estimator is negligible for a single row $Y_i^\beta$, summing row contributions to a shared heavy key $j$ in $dV_j$ or $dK_j$ can accumulate same-sign bias across queries. Appendix~\ref{app:bias} proves this rigorously (Proposition~\ref{prop:bias}): on an explicit causal instance with $m$ active queries sharing a heavy key $K_1$, self-normalized estimation with per-row budget $r = o(\sqrt{m})$ produces a bias in $dV_1$ of order $\Omega(m/r)$, exceeding any fixed multiple of $\norm{G}_F = \sqrt{m}$.

\subsection{Reciprocal-Corrected Two-Mask Backward Estimator}

To eliminate the $O(1/r)$ denominator bias without increasing per-row work by $\sqrt{n}$, we replace division by a random denominator with an explicit fixed-depth geometric-series estimator of $\alpha_i^{-1}$, inspired by random-product reciprocal estimators~\cite{moka2019,chopin2025}.

Fix a row $i$, a base backward budget $r_B \ge 4$, and a truncation depth $J \ge 1$. Draw $J-1$ independent mass roles with geometrically decreasing budgets
\begin{equation}\label{eq:chain}
 a_\ell := \max\bigl\{4, \lceil r_B (3/4)^{\ell-1} \rceil\bigr\} \quad (1 \le \ell \le J-1),
 \qquad
 \widehat\alpha_{i,\ell} := \sum_{j=1}^n A_{ij}^{[\ell]},
\end{equation}
and define the truncated reciprocal estimator
\begin{equation}\label{eq:Rdef}
 \R_{i,J} := \frac{1}{2} \sum_{k=0}^{J-1} \prod_{\ell=1}^{k} \left(1 - \frac{\widehat\alpha_{i,\ell}}{2}\right),
\end{equation}
where the empty product ($k=0$) equals $1$. The prefix products are evaluated sequentially in increasing order of $\ell$: initialize $\mathrm{prod} \gets 1$ and $\mathrm{acc} \gets 1/2$, then for $\ell = 1,\ldots,J-1$ update $\mathrm{prod} \gets \mathrm{prod}\cdot(1 - \widehat\alpha_{i,\ell}/2)$ and $\mathrm{acc} \gets \mathrm{acc} + \mathrm{prod}/2$. (Reversing the factor order would assign the largest budget to the highest-order term and break the variance bound.)

\begin{lemma}[Fixed-depth reciprocal moments and budget]\label{lem:chain}
Fix a row $i$ with $\alpha_i \in [1/2,1]$ and let $r \ge 4$. Suppose the $J-1$ mass roles in~\eqref{eq:chain}--\eqref{eq:Rdef} (with $r$ in place of $r_B$) use mutually independent seeds and each role is at least pairwise independent across keys. Then
\begin{equation}\label{eq:chainmom}
 \E[\R_{i,J}] = \frac{1 - (1 - \alpha_i/2)^J}{\alpha_i}, \qquad
 \alpha_i^2 \Var(\R_{i,J}) \le \frac{3}{5r}, \qquad
 U := \sum_{\ell=1}^{J-1} a_\ell \le 4r + 4(J-1).
\end{equation}
\end{lemma}

The proof is given in Appendix~\ref{app:chain_proof}. Notice that the bias magnitude $(1-\alpha_i/2)^J/\alpha_i \le 2(3/4)^J$ decays exponentially in $J$, while the total sampling budget $U$ grows only linearly in $r$ and $J$.

For a single whole-head backward candidate, each row $i \in [n]$ uses four mutually independent pools of fresh seeds: two data roles with weights $A_{ij}^{(1)}, A_{ij}^{(2)}$ (each of budget $r_B$) and two independent reciprocal chains $\R_i^{(1)}, \R_i^{(2)}$ constructed via~\eqref{eq:chain}--\eqref{eq:Rdef}. For any feature $f = (f_1,\ldots,f_n)$, define the symmetric covariance estimator
\begin{equation}\label{eq:covestimate}
 \widehat C_i(f) := \frac{\R_i^{(1)} \R_i^{(2)}}{2} \sum_{j,k=1}^n A_{ij}^{(1)} A_{ik}^{(2)} (c_{ij} - c_{ik})(f_j - f_k).
\end{equation}
Writing $L_{i,a}(g) := \sum_{j=1}^n A_{ij}^{(a)} g_j$ for $a \in \{1,2\}$ and $cf := (c_{ij} f_j)_{j=1}^n$, the double sum expands into four products of linear sums over selected keys:
\begin{equation}\label{eq:numer}
 \sum_{j,k=1}^n A_{ij}^{(1)} A_{ik}^{(2)} (c_{ij} - c_{ik})(f_j - f_k)
 = L_{i,2}(1) L_{i,1}(cf) + L_{i,1}(1) L_{i,2}(cf) - L_{i,1}(c) L_{i,2}(f) - L_{i,2}(c) L_{i,1}(f).
\end{equation}
Hence $\widehat C_i(f)$ is computed in linear time in the number of selected keys without enumerating pairs. Letting $e_j(\ell) := \ind\{\ell = j\}$, a single whole-head backward candidate $\widetilde T_B = (\widetilde{dQ}, \widetilde{dK}, \widetilde{dV})$ is given by
\begin{align}\label{eq:backward}
 \widetilde{dQ}_i &= \frac{\widehat C_i(K)}{\sqrt{h}}, &
 \widetilde{dK}_j &= \frac{1}{\sqrt{h}} \sum_{i=1}^n \widehat C_i(e_j) q_i, &
 \widetilde{dV}_j &= \frac{1}{2} \sum_{i=1}^n \R_i^{(1)} \bigl(A_{ij}^{(1)} + A_{ij}^{(2)}\bigr) G_i.
\end{align}
For $\widetilde{dK}$, note that $L_{i,a}(e_j) = A_{ij}^{(a)}$ and $L_{i,a}(ce_j) = A_{ij}^{(a)} c_{ij}$, so the scalars $L_{i,a}(1)$ and $L_{i,a}(c)$ are computed once per row and reused for every selected key $j$, while keys selected by neither data role contribute zero.

To boost confidence across the entire head without increasing per-row variance budgets by a factor of $\log(2\nu/\delta)$, we independently generate an odd number $H$ of whole-head candidates $\widetilde T_B^{(1)}, \ldots, \widetilde T_B^{(H)}$ and select the candidate minimizing its median direct-sum Frobenius distance to all $H$ candidates (including itself), breaking ties by smallest index (cf.\ robust Banach-space aggregation~\cite{minsker2015}).

\begin{proposition}[Backward moments and whole-head majority concentration]\label{prop:backward}
Fix $\tilde\varepsilon_B \in (0,1]$, $\nu \ge 1$, and $\delta \in (0,1)$. Conditioned on inputs $(Q,K,V)$, normalizers satisfying~\eqref{eq:normal}, forward samples, and upstream gradient $G$, suppose each backward candidate uses independent seeds across rows, roles, and candidates, with at least pairwise independence across keys. Set
\begin{equation}\label{eq:back_params}
 r_B := \lceil 80 / \tilde\varepsilon_B^2 \rceil, \qquad
 J := \left\lceil \frac{\ln(64\sqrt{n}/\tilde\varepsilon_B)}{\ln(4/3)} \right\rceil, \qquad
 H := \oddceil\!\left(\frac{2\ln(4\nu/\delta)}{\ln(16/7)}\right),
\end{equation}
where $\oddceil(x)$ denotes the least positive odd integer not smaller than $x$. Then any single candidate $\widetilde T_B$ in~\eqref{eq:backward} satisfies
\begin{equation}\label{eq:fullmom}
 \Var(\widetilde T_B) \le \frac{A_*^2 \norm{G}_F^2}{r_B}, \qquad
 \norm{\E[\widetilde T_B] - T_B^\beta}_{\oplus F} \le \left(\frac{3}{4}\right)^J \sqrt{n}\, A_* \norm{G}_F.
\end{equation}
Moreover, the probability that at least half of the $H$ independent candidates lie outside the ball $\{\,T : \norm{T - T_B^\beta}_{\oplus F} \le \tilde\varepsilon_B A_* \norm{G}_F / 3\,\}$ is at most $(7/16)^{H/2} \le \delta/(4\nu)$.
\end{proposition}

\subsection{Explicit Parameter Schedule and Per-Row Marked-Key Cap}

A single attention head uses $\mathcal{R} := 1 + 2HJ$ roles per real query: one forward role plus $H$ backward candidates, each comprising $2$ data roles and $2(J-1)$ mass roles. We allocate the joint failure budget $\delta$ across six components:
\[
 \delta_F = \delta_B = \frac{\delta}{4}, \qquad
 \delta_C = \delta_L = \delta_N = \delta_S = \frac{\delta}{8},
\]
corresponding respectively to forward accuracy, backward accuracy, per-row marked-key count, random-permutation block load and timeout, normalization estimation, and adaptive reporting false negatives.

Collect the full parameter schedule for statistical tolerances $(\tilde\varepsilon_F, \tilde\varepsilon_B) \in (0,1]^2$:
\begin{align}\label{eq:budgets}
 \ell_0 &= \lceil \log_4(8\nu n/\delta) \rceil, &
 r_F &= \left\lceil 112 \ell_0 (1+\tilde\varepsilon_F)^2 / \tilde\varepsilon_F^2 \right\rceil, &
 k &= 2\ell_0, \\
 r_B &= \lceil 80/\tilde\varepsilon_B^2 \rceil, &
 J &= \left\lceil \frac{\ln(64\sqrt{n}/\tilde\varepsilon_B)}{\ln(4/3)} \right\rceil, &
 H &= \oddceil\!\left(\frac{2\ln(4\nu/\delta)}{\ln(16/7)}\right), \notag
\end{align}
with shortest integer hash bit length $b_H := \lceil \log_2(n\mathcal{R}) \rceil$, so that $2^{b_H} \ge n\mathcal{R}$. Define the expected-count upper bound and per-row distinct-key cap
\begin{equation}\label{eq:allcaps}
 \mu := r_F + 2H(r_B + U) + 1, \qquad
 s := \min\!\left\{n,\ \mu + \left\lceil \sqrt{55 \ell_0 \mu + 16 \ell_0^2} \right\rceil\right\}.
\end{equation}

\begin{lemma}[High-probability bound on distinct marked keys per row]\label{lem:counts}
Under~\eqref{eq:normal}, \eqref{eq:budgets}, and~\eqref{eq:allcaps}, for every fixed real row $i \in [n]$ we have $\Prb\{|\Omega_i| > s\} \le 4^{-\ell_0}$. Consequently, across all $\nu n$ real rows in up to $\nu$ calls, $\Prb\{\exists \text{ call, } i \in [n] : |\Omega_i| > s\} \le \delta_C = \delta/8$. Furthermore,
\begin{equation}\label{eq:sorder}
 s = O\!\left(\tilde\varepsilon_F^{-2} \ln\frac{2\nu n}{\delta}
   + \tilde\varepsilon_B^{-2} \ln\frac{2\nu}{\delta}
   + \ln\frac{2\nu}{\delta} \ln\frac{2n}{\tilde\varepsilon_B}\right).
\end{equation}
\end{lemma}

The proofs of Propositions~\ref{prop:forward} and~\ref{prop:backward} and Lemma~\ref{lem:counts} are self-contained and given in Appendix~\ref{app:stats} (see also~\cite{schmidt1995} for background on limited-independence concentration).

Notice the algorithmic bottleneck: once $\Omega_i$ is known for every row $i \in [n]$, the classical host fetches $(K_j, V_j)$ for $j \in \Omega_i$, recomputes the role indicators and HT weights using the saved seeds, and evaluates~\eqref{eq:forward} and~\eqref{eq:backward} in time linear in $ns$. By contrast, discovering $\Omega_i$ classically by evaluating~\eqref{eq:pps} pairwise inspects all $n(n+1)/2$ admissible pairs, requiring $\Theta(n^2 h)$ scalar multiply-adds (plus finite-precision arithmetic and hash evaluations). Sections~\ref{sec:coherent}--\ref{sec:search} replace this pairwise scan with a paid-access quantum reporting algorithm.

\section[Batched Coherent Access]{Paid Batched Coherent Access and Predicate Evaluation}\label{sec:coherent}

Let the lane count and key-block width $t \in [1,n]$ be a power of two (for an arbitrary lane capacity $t_0 \ge 1$, take $t = 2^{\lfloor \log_2 \min\{t_0, n\}\rfloor}$, losing at most a constant factor). Define the padded table length and block count
\[
 N := t \lceil n/t \rceil \in [n, 2n), \qquad B := \frac{N}{t} = \lceil n/t \rceil.
\]
Queries are partitioned into $B$ batches of $t$ lanes; in the last batch, any lane beyond index $n$ is permanently disabled (skipping normalization, sampling, search, and output). Padded key slots $j \in \{n+1,\ldots,N\}$ carry an invalid flag and are assigned finite weight $w_{ij}^\beta = 0$ for all $i \in [n]$, so $\Omega_i \subseteq [n]$ always.

\subsection{Reversible Batched Classical-Table Lookup}\label{sec:loading}

Let $\sigma \colon [N] \to [N]$ be the bijection mapping physical table slots to original key indices (the identity permutation during normalization, and an independent random permutation during search). Within key block $b \in [B]$, local address $x \in [t]$ refers to original key index $j_b(x) := \sigma((b-1)t + x)$. Fixing a block $b$ and a coordinate $\ell \in [h]$, write $j(x) := j_b(x)$ and let $D_x \in \{0,1\}^w$ be the $w$-bit encoding of $K_{j(x),\ell}$ (or, during index lookup, the encoding of the original key index and validity bit), with $w \ge \lceil \log_2(2n)\rceil$.

Each lane $a \in [t]$ holds a local address register $J_a \in [t]$ (encoding $x-1$ in $\log_2 t$ qubits) and a $w$-qubit target register $Y_a$. Writing boldface for $t$-tuples of lane registers, the batched classical-table lookup unitary is
\begin{equation}\label{eq:lookup}
 L_D \ket{\bm J}\ket{\bm Y}\ket{0}_{\rm aux}
 = \ket{\bm J}\left(\bigotimes_{a=1}^t \ket{Y_a \oplus D_{J_a}}\right)\ket{0}_{\rm aux},
\end{equation}
where $\oplus$ denotes bitwise XOR. For example, applying Hadamard gates to zero-initialized address registers followed by $L_D$ on zero target registers prepares $\bigotimes_{a=1}^t \bigl(t^{-1/2}\sum_{x=1}^t \ket{x}\ket{D_x}\bigr)$; during Grover search the address amplitudes evolve while the same linear operator~\eqref{eq:lookup} is invoked.

Following the reversible sorting-and-propagation construction of Beals et~al.~\cite{beals2013}, we implement $L_D$ on computational basis states as follows:
\begin{enumerate}
\item Load the $t$ classical table words $D_1,\ldots,D_t$ into ancilla registers via $X$ gates and format $2t$ four-field packets $(\text{address}, \text{type}, \text{target}, \text{data})$: response packets $(x, \mathsf{A}, 0, D_x)$ and request packets $(J_a, \mathsf{Q}, Y_a, 0)$.
\item Sort the $2t$ packets by $(\text{address}, \text{type})$ using a bitonic sorting network, keeping one swap-record bit per comparator so that every request packet with address $x$ lies to the left of the unique response packet $(x, \mathsf{A}, 0, D_x)$.
\item Propagate response data leftward in $\lceil \log_2(2t)\rceil$ doubling layers: layer~$0$ sets a response flag and copies $D_x$ only at response positions; layer~$k+1$ copies layer~$k$ at any position $r$ that already holds data, and otherwise copies the flag and data from position $r + 2^k$ whenever that position exists, shares the same address, and has flag~$1$. Retaining old layers makes every step a controlled XOR into fresh zero qubits:
\[
 \ket{P^\uparrow}\ket{P^{[0]},\ldots,P^{[k]}}\ket{0}
 \longmapsto
 \ket{P^\uparrow}\ket{P^{[0]},\ldots,P^{[k]},P^{[k+1]}}.
\]
\item XOR the propagated data word into the target field $Y_a$ of each request packet.
\item Run the propagation layers in reverse to clear all layer ancillas, invert the sorting network using the swap records (since the sort key depends only on address and unaltered type), unformat the packets, and unload the classical words $D_1,\ldots,D_t$ via $X$ gates.
\end{enumerate}

\begin{center}\small
\begin{tabularx}{\linewidth}{@{}rXl@{}}\toprule
\multicolumn{3}{l}{\textbf{Subroutine 1.} Batched coherent lookup of one classical key coordinate ($L_D$)}\\\midrule
1 & Inject classical table words $D_1,\ldots,D_t$ and format $2t$ packets. & $O(tw)$\\
2 & Bitonic-sort packets by $(\text{address},\text{type})$, storing swap bits. & $O(tw\log^2(2t))$\\
3 & Execute $\lceil\log_2(2t)\rceil$ propagation layers and XOR into request targets. & $O(tw\log(2t))$\\
4 & Unpropagate all layers and invert sorting to restore order and clear ancillas. & $O(tw\log^2(2t))$\\
5 & Unformat packets and unload classical words $D_1,\ldots,D_t$. & $O(tw)$\\\bottomrule
\end{tabularx}
\end{center}

\begin{lemma}[Correctness and cost of batched lookup]\label{lem:lookup}
Subroutine~1 implements the unitary~\eqref{eq:lookup} on all superpositions of $\ket{\bm J}\ket{\bm Y}$, resets all routing, swap, and propagation ancillas to $\ket{0}$, and requires gate count $G_L$, logical depth, and peak logical qubits bounded by
\begin{align}\label{eq:localcost}
 G_L &= O\bigl(tw\log^2(2t)\bigr), \notag\\
 \text{logical depth} &= O\bigl(\log^2(2t)[\log(2t) + \log(w+1)]\bigr), \\
 \text{peak qubits} &= O\bigl(tw\log(2t)\bigr). \notag
\end{align}
\end{lemma}

The proof is given in Appendix~\ref{app:lookup}. Multiple lanes requesting the same address $x$ share a single response packet; no extra factor of $t$ is incurred for broadcast collisions.

\subsection{Coordinate-Wise Coherent MAC and Clean-Boundary Phase Oracle}

Fix a batch of $t$ query lanes where active lane $a$ is assigned real query $i_a \in [n]$ and holds an arbitrary address superposition $\sum_{x=1}^t \gamma_x \ket{x}$. First, one call to Subroutine~1 fetches the original key index $j(x)$ and validity bit into each lane so that causal admissibility ($j(x) \le i_a$ and valid) can be checked.

Next, the inner product is accumulated coordinate by coordinate to avoid storing $h$-dimensional key vectors in quantum memory. Let $S_{\ell-1}(x)$ be the partial sum after $\ell-1$ coordinates ($S_0(x) = 0$). For coordinate $\ell \in [h]$, write $q = q_{i_a,\ell}$, $k = K_{j(x),\ell}$, and let $p$ be their finite-precision product. Keeping guard bits so that fixed-point addition $S_\ell(x) = S_{\ell-1}(x) + p$ is reversible, a single round acts on $(\text{address}, \text{query word}, \text{key word}, \text{product}, \text{accumulator})$ (with the invariant register $\ket{j(x)}$ omitted) as
\begin{equation}\label{eq:mac}
\begin{aligned}
 &\ket{x, 0, 0, 0, S_{\ell-1}(x)}
 \xrightarrow{\text{inject } q} \ket{x, q, 0, 0, S_{\ell-1}(x)}
 \xrightarrow{L_D} \ket{x, q, k, 0, S_{\ell-1}(x)} \\
 &\qquad \xrightarrow{\text{multiply}} \ket{x, q, k, p, S_{\ell-1}(x)}
 \xrightarrow{\text{add}} \ket{x, q, k, p, S_\ell(x)} \\
 &\qquad \xrightarrow{\text{unmultiply}} \ket{x, q, k, 0, S_\ell(x)}
 \xrightarrow{L_D^\dagger} \ket{x, q, 0, 0, S_\ell(x)}
 \xrightarrow{\text{unload } q} \ket{x, 0, 0, 0, S_\ell(x)}.
\end{aligned}
\end{equation}
In each round, all $t$ lanes share one call to $L_D$ and one call to $L_D^\dagger$, reusing a single operand and product register across coordinates. If $\ell < h$, the circuit proceeds to coordinate $\ell + 1$; after round $h$, the state is $\sum_x \gamma_x \ket{x, j(x), S_h(x)}$.

For admissible keys, reversible arithmetic computes the finite score $s_{ij}$ from $S_h(x)/\sqrt{h}$ and the finite weight $w_{ij}^\beta$:
\[
 \ket{x, S_h(x)}\ket{0,0} \longmapsto
 \ket{x, S_h(x)}\ket{s_{ij}, 0} \longmapsto
 \ket{x, S_h(x)}\ket{s_{ij}, w_{ij}^\beta},
\]
setting $w_{ij}^\beta = 0$ on invalid or non-causal slots. To evaluate the exact threshold predicate~\eqref{eq:pps} without intermediate rounding error in $w_{ij}^\beta / Z_i^{(0)}$, observe that for any hash value $u = H_{i,\xi}(j) \in \{0,\ldots,2^{b_H}-1\}$ and positive finite $Z_i^{(0)}$,
\[
 u < T_{ij}^\xi = \left\lceil 2^{b_H} \min\left\{1, \frac{a_\xi w_{ij}^\beta}{Z_i^{(0)}}\right\} \right\rceil
 \iff
 u Z_i^{(0)} < 2^{b_H} a_\xi w_{ij}^\beta.
\]
Indeed, if $a_\xi w_{ij}^\beta \ge Z_i^{(0)}$ then $T_{ij}^\xi = 2^{b_H}$ and $u Z_i^{(0)} < 2^{b_H} Z_i^{(0)} \le 2^{b_H} a_\xi w_{ij}^\beta$ holds for all $u < 2^{b_H}$; if $a_\xi w_{ij}^\beta < Z_i^{(0)}$ then $u < \lceil 2^{b_H} a_\xi w_{ij}^\beta / Z_i^{(0)} \rceil$ holds if and only if $u < 2^{b_H} a_\xi w_{ij}^\beta / Z_i^{(0)}$ because $u$ is an integer. The circuit aligns both products on a common binary scale and compares them exactly in integer arithmetic. On the classical side, the verifier computes $T_{ij}^\xi$ via exact integer quotient-and-remainder ceiling (clamped to $[0, 2^{b_H}]$), guaranteeing that the quantum predicate and the classical HT probability $\pi_{ij}^\xi$ agree on every $(i,j,\xi)$.

The circuit iterates sequentially over all $\mathcal{R}$ roles $\xi$, evaluating the degree-$(k-1)$ polynomial hash $H_{i,\xi}(j)$ over $\mathbb{F}_{2^{b_H}}$ (by Horner's method), computing $F_{ij}^\xi$, adding $F_{ij}^\xi$ into a role-hit counter $m \in \{0,\ldots,\mathcal{R}\}$, and uncomputing the temporary hash and flag registers:
\[
 \ket{m}\ket{0,0}
 \longmapsto \ket{m}\ket{H_{i,\xi}(j), F_{ij}^\xi}
 \longmapsto \ket{m + F_{ij}^\xi}\ket{0,0}.
\]
After all $\mathcal{R}$ roles finish, the circuit sets the combined predicate qubit $F_{ij} := \ind\{m > 0\}$, which equals $1$ if and only if $j \in \Omega_i$. Let $E$ denote this entire evaluation unitary from $\ket{\bm J}\ket{0}_{\rm aux}$ to the predicate qubits, and let $c_a \in \{0,1\}$ indicate whether lane $a$ is active in the current step. Applying $Z_{\rm act} := \bigotimes_{a=1}^t Z_a^{c_a}$ to the predicate qubits followed by $E^\dagger$ yields the clean-boundary phase oracle:
\begin{equation}\label{eq:clean}
 E^\dagger Z_{\rm act} E \ket{\bm J}\ket{0}_{\rm aux}
 = (-1)^{\sum_{a=1}^t c_a F_{i_a, j(J_a)}} \ket{\bm J}\ket{0}_{\rm aux}.
\end{equation}

\begin{center}\small
\begin{tabularx}{\linewidth}{@{}rXl@{}}\toprule
\multicolumn{3}{l}{\textbf{Subroutine 2.} Batched clean-boundary phase oracle for $F_{ij}$}\\\midrule
1 & Lookup original indices $j(x)$ and check validity and causality ($j(x)\le i_a$). & $O(G_L + t\log(2n))$\\
2 & For $\ell = 1,\ldots,h$, run~\eqref{eq:mac}; return to Subroutine~1 only if $\ell < h$. & $O(h G_L) + \wtO(th\poly(\beta_{\rm w}))$\\
3 & Compute finite score $s_{ij}$ and finite weight $w_{ij}^\beta$ from $S_h(x)$. & $\wtO(t\poly(\beta_{\rm w}))$\\
4 & Loop over $\mathcal{R}$ roles: evaluate hash, exact product comparison, increment counter, uncompute; set $F_{ij} = \ind\{m > 0\}$. & $\wtO(t\poly(\beta_{\rm w}))$\\
5 & Apply $Z_{\rm act}$ to active lanes and run Steps~4--1 in reverse ($E^\dagger$). & Constant factor of Steps~1--4\\\bottomrule
\end{tabularx}
\end{center}

\begin{lemma}[Clean-boundary lane factorization and query cost]\label{lem:clean}
Fix the classical data, normalizers, hash seeds, and activity bits $(c_a)_{a=1}^t$.
\begin{enumerate}
\item On the subspace with shared ancillas initialized to $\ket{0}_{\rm shared}$, the operator $E^\dagger Z_{\rm act} E$ in~\eqref{eq:clean} equals the tensor product of per-lane phase operators $\bigotimes_{a=1}^t O_a^{c_a}$, where $O_a \ket{x} = (-1)^{F_{i_a, j(x)}} \ket{x}$, and returns $\ket{0}_{\rm shared}$ intact.
\item Conditioned on any prior classical measurement transcript, if the $t$ lanes (together with their local control registers) are in a product state $\bigotimes_{a=1}^t \ket{\psi_a}$ at a query boundary, then executing~\eqref{eq:clean}, local per-lane diffusion operators, and single-lane measurements preserves this product-state structure across all remaining lanes.
\item Under the parameter schedule~\eqref{eq:budgets}, one execution of Subroutine~2 uses total logical work $\wtO(th\poly(\beta_{\rm w}))$, logical quantum depth $\wtO(h\poly(\beta_{\rm w}))$, and peak logical space $\wtO(t\poly(\beta_{\rm w}))$.
\end{enumerate}
\end{lemma}

The proof is given in Appendix~\ref{app:clean}. Because $\mathcal{R} = 1 + 2HJ$, $k = 2\ell_0$, and $b_H = \lceil \log_2(n\mathcal{R})\rceil$ are all polylogarithmic in $(2n, 2\nu/\delta, 2/\varepsilon)$, the role loop in Step~4 contributes $\wtO(t\poly(\beta_{\rm w}))$ work and $\wtO(\poly(\beta_{\rm w}))$ depth. The normalization circuits in Section~\ref{sec:normal} use only the lookup, MAC, weight, and threshold-comparison components of Subroutine~2 and obey the same per-query work, depth, and space bounds.

\section[Normalization, Shuffling, and Reporting]{Blockwise Normalization, Random Shuffling, and Adaptive Reporting}\label{sec:search}

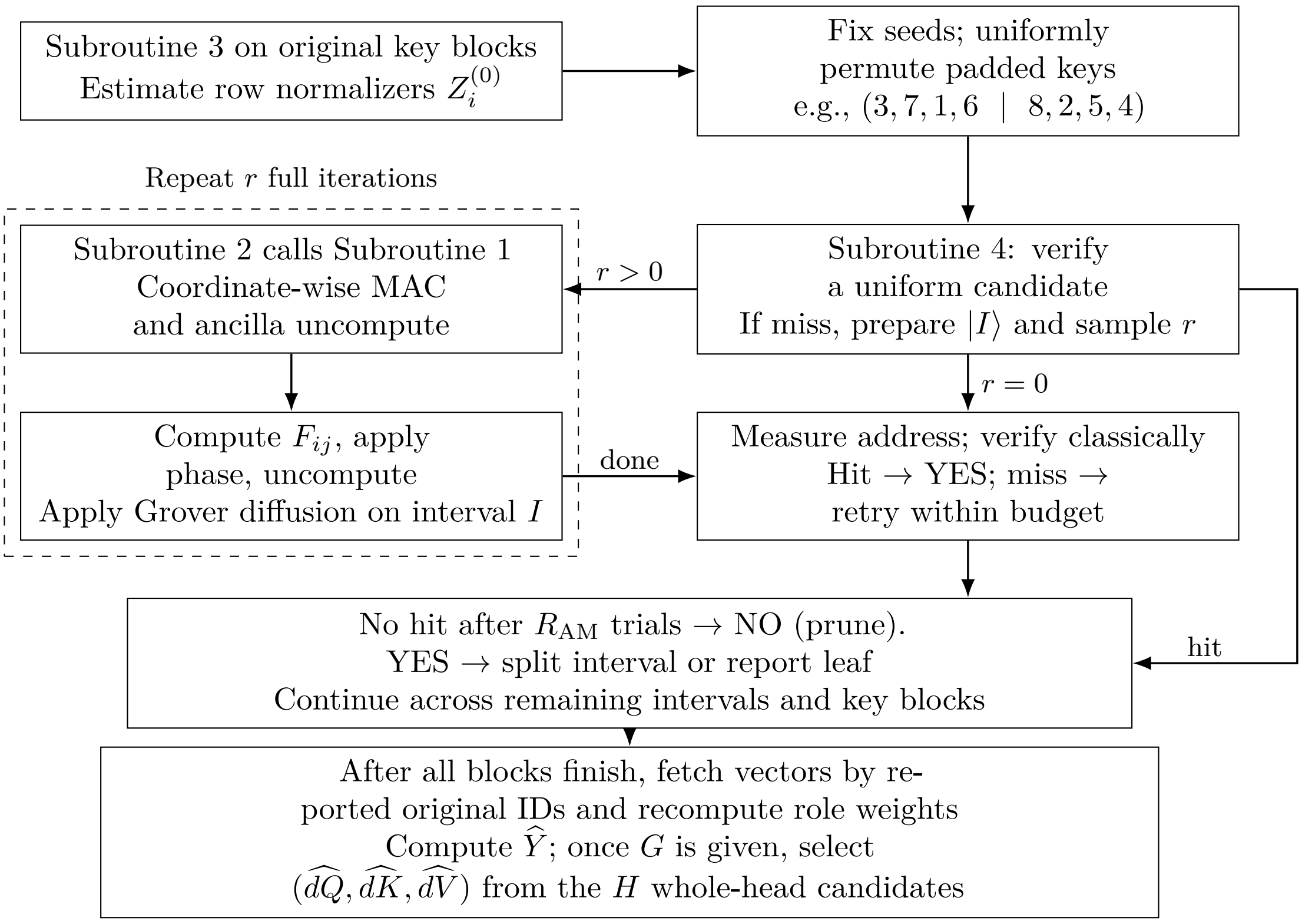
\begin{figure}[tbp]
\centering
\begin{tikzpicture}[>=Latex,font=\small,
 box/.style={draw,align=center,text width=5.8cm,minimum height=1.10cm,inner sep=4pt},
 flow/.style={->,line width=.65pt},note/.style={font=\footnotesize,inner sep=2pt}]
\node[box] (z) at (0,0) {Subroutine~3 on original key blocks\\Estimate row normalizers $Z_i^{(0)}$};
\node[box] (perm) at (7.60,0) {Fix seeds; uniformly permute padded keys\\e.g., $(3,7,1,6 \mid 8,2,5,4)$};
\node[box] (trial) at (7.60,-2.45) {Subroutine~4: verify a uniform candidate\\If miss, prepare $\ket{I}$ and sample $r$};
\node[box] (load) at (0,-2.45) {Subroutine~2 calls Subroutine~1\\Coordinate-wise MAC and ancilla uncompute};
\node[box] (phase) at (0,-4.55) {Compute $F_{ij}$, apply phase, uncompute\\Apply Grover diffusion on interval $I$};
\node[draw,dashed,fit=(load)(phase),inner sep=5pt] (loop) {};
\node[note,above=3pt of loop.north] {Repeat $r$ full iterations};
\node[box] (measure) at (7.60,-4.55) {Measure address; verify classically\\Hit $\to$ YES; miss $\to$ retry within budget};
\node[box,text width=11.0cm] (decision) at (3.80,-6.65) {No hit after $R_{\rm AM}$ trials $\to$ NO (prune). YES $\to$ split interval or report leaf\\Continue across remaining intervals and key blocks};
\node[box,text width=11.6cm] (out) at (3.80,-8.55) {After all blocks finish, fetch vectors by reported original IDs and recompute role weights\\Compute $\widehat Y$; once $G$ is given, select $(\widehat{dQ},\widehat{dK},\widehat{dV})$ from the $H$ whole-head candidates};
\draw[flow] (z.east)--(perm.west);
\draw[flow] (perm.south)--(trial.north);
\draw[flow] (trial.west)--node[note,above]{$r>0$}(load.east);
\draw[flow] (load.south)--(phase.north);
\draw[flow] (phase.east)--node[note,above]{done}(measure.west);
\draw[flow] (trial.south)--node[note,right,xshift=2pt]{$r=0$}(measure.north);
\draw[flow] (measure.south)--(measure.south |- decision.north);
\draw[flow] (trial.east)--++(.65,0) |- node[note,pos=.78,above]{hit}(decision.east);
\draw[flow] (decision.south)--(out.north);
\end{tikzpicture}
\caption{Control flow of a single attention-head invocation. The vertical bar marks a block boundary after random permutation (here local index $x=1$ of block~2 carries original key index $j_2(1)=8$). Inside the dashed box, each iteration executes one clean-boundary phase query (Subroutine~2) followed by local Grover diffusion on $I$; measurement occurs only after all $r$ iterations finish and shared ancillas are uncomputed. Exceeding the block-load cap $K_{\rm cap}$, per-row cap $s$, or step limit terminates Subroutine~4 with $\FAIL$.}
\label{fig:search}
\end{figure}

We now assemble the three algorithmic stages of a single head invocation: estimating row normalizers on original key blocks, applying an independent random key permutation, and reporting all marked key indices per block. Figure~\ref{fig:search} summarizes the end-to-end control flow.

\subsection{Blockwise Normalization Estimation}\label{sec:normal}

Keep the keys in their original order ($\sigma = \mathrm{id}$) and partition $[N]$ into $B = N/t$ blocks of width $t$. For each query batch and each key block $b \in [B]$, only lanes assigned to real queries $i \in [n]$ whose causal prefix $[i]$ intersects block $b$ are active; blocks strictly beyond $i$ contribute zero.

For each active pair $(i,b)$, we first invoke a bounded-time D\"urr--H\o yer maximum-finding procedure~\cite{durr1996} over the $t$ block positions (with invalid and non-causal weights set to $0$) to obtain a verified maximum candidate weight $m_{ib}$. Each internal non-power-of-two uniform draw is implemented via bounded fair-coin rejection sampling (detailed in Appendix~\ref{app:normal}), and the search is repeated $R_M$ times independently, keeping the largest verified candidate. If $m_{ib} = 0$, the block estimate is set to $0$ and amplitude estimation is skipped for that lane.

If $m_{ib} > 0$, define the scaled block sum and quantized integer weights with bit length $b_e := \lceil \log_2(t/\rho)\rceil$ (fixing a constant internal relative tolerance $\rho \in (0, 1/32]$, e.g.\ $\rho = 1/32$):
\begin{equation}\label{eq:quantized_weights}
 z_{ib} := \sum_{j \in \mathcal{B}_b} \frac{w_{ij}^\beta}{m_{ib}}, \qquad
 X_{ij} := \left\lfloor 2^{b_e} \min\!\left\{1, \frac{w_{ij}^\beta}{m_{ib}}\right\} \right\rfloor.
\end{equation}
Whenever $m_{ib}$ equals the true block maximum, every relative weight lies in $[0,1]$ and every maximum element encodes to $X_{ij} = 2^{b_e}$. To estimate $\sum_{j \in \mathcal{B}_b} X_{ij} / 2^{b_e}$, each active lane prepares a uniform superposition over local address $x \in [t]$ and $b_e$-bit integer $u \in \{0,\ldots,2^{b_e}-1\}$, computes $w_{i,j(x)}^\beta$ via the batched MAC and weight circuits, writes the exact integer comparison bit $\ind\{(u+1) m_{ib} \le 2^{b_e} w_{i,j(x)}^\beta\}$ (which equals $\ind\{u < X_{i,j(x)}\}$), and uncomputes the weight and shared lookup ancillas. On the clean ancilla subspace, this prepares
\[
 \frac{1}{\sqrt{t\,2^{b_e}}} \sum_{x=1}^t \sum_{u=0}^{2^{b_e}-1}
 \ket{x,u}\ket{\ind\{u < X_{i,j(x)}\}},
\]
whose flag-qubit acceptance probability is $p_{ib} := \sum_{j \in \mathcal{B}_b} X_{ij} / (t 2^{b_e})$. On the good maximum event, $p_{ib} \ge 1/t$.

Because the state-preparation unitary factorizes across lanes ($P = \bigotimes_{a=1}^t P_a$) on the clean ancilla subspace, we run quantum amplitude estimation~\cite{brassard2002} in parallel across all active lanes of the batch: each lane uses its own phase-estimation qubits to control its local reflections $S_\chi$ and $S_0$, while the shared operators $P^\dagger$ and $P$ act on the full batch (canceling to $P_a P_a^\dagger = I$ whenever lane $a$'s control qubit is $0$). Repeating $R_A$ times sequentially (reusing the same quantum registers), taking the classical median, and multiplying by $t$ yields $\widehat z_{ib}$. The classical host immediately folds $m_{ib}\widehat z_{ib}$ into a streaming accumulator for row $i$ and releases the block buffer, retaining only $O(n)$ accumulators overall.

\begin{center}\small
\begin{tabularx}{\linewidth}{@{}rXl@{}}\toprule
\multicolumn{3}{l}{\textbf{Subroutine 3.} Blockwise estimation of one-sided row normalizers $Z^{(0)}$}\\\midrule
1 & Activate only real query lanes whose causal prefix intersects block $b$. & $\wtO(nB)$\\
2 & Run $R_M$ bounded-time maximum-finding trials per active lane; if $m_{ib}=0$, record block contribution $0$. & $\wtO(ht^{3/2}\poly(\beta_{\rm w}))$/group\\
3 & For lanes with $m_{ib} > 0$, run $R_A$ sequential rounds of locally controlled QAE to obtain $\widehat z_{ib}$. & $\wtO(ht^{3/2}\poly(\beta_{\rm w}))$/group\\
4 & Stream-accumulate $\widehat Z_i = \sum_{b=1}^B m_{ib}\widehat z_{ib}$ per real row $i \in [n]$; if $0 < \widehat Z_i < \infty$ for all $i \in [n]$, output $Z_i^{(0)} = \frac{3}{2}\widehat Z_i$, else return $\FAIL$. & $\wtO(nB\poly(\beta_{\rm w}))$\\\bottomrule
\end{tabularx}
\end{center}

\begin{proposition}[Blockwise normalization guarantee and cost]\label{prop:normal}
Assume every real query row $i \in [n]$ has at least one strictly positive finite weight ($Z_i^\beta > 0$). Run Subroutine~3 with fixed internal tolerance $\rho \in (0, 1/32]$, per-operation merge rounding error at most $\rho / [4(B+1)]$, and repetition counts chosen for failure budget $\delta_N = \delta/8$ across up to $\nu$ calls (specified in Appendix~\ref{app:normal}). Let $\mathcal{G}_N$ be the event that in all calls every real row passes the check $0 < \widehat Z_i < \infty$ and satisfies~\eqref{eq:normal}. Then $\Prb(\mathcal{G}_N^c) \le \delta_N$. Each query-batch/key-block group executes $\wtO(\sqrt{t})$ batched queries, and the per-call normalization work and logical quantum depth are
\begin{equation}\label{eq:normalcost}
 W_Z = \wtO\!\left(\frac{h n^2}{\sqrt{t}} \poly(\beta_{\rm w})\right), \qquad
 D_Z = \wtO\!\left(\frac{h n^2}{t^{3/2}} \poly(\beta_{\rm w})\right).
\end{equation}
\end{proposition}

The proof is given in Appendix~\ref{app:normal}. Checking $0 < \widehat Z_i < \infty$ on every real row ensures that a zero or overflowing estimate on the failure event $\mathcal{G}_N^c$ immediately triggers $\FAIL$ rather than division by zero in~\eqref{eq:normal}.

\subsection{Independent Random Permutation and Block-Load Concentration}\label{sec:shuffle}

Once $Z^{(0)}$ and all hash seeds are fixed, the marked sets $\Omega_1,\ldots,\Omega_n \subseteq [n]$ are mathematically determined by~\eqref{eq:pps} (though not yet enumerated). Under the original key ordering, all marked keys of a row could concentrate inside a single block. To balance per-block loads uniformly across all inputs, the classical host draws a fresh uniform permutation $\sigma$ of the padded index set $[N]$, independent of the hash seeds and normalizers, and physically rearranges the key table so that slot $u \in [N]$ holds the record $(\sigma(u), \text{valid}(\sigma(u)), K_{\sigma(u)})$. All queries share this single permuted table; causality checks, hash evaluations, and returned indices always use the original key ID $\sigma(u)$.

We generate $\sigma$ via Fisher--Yates shuffling using fair random bits with bounded rejection retries: each step attempts at most $L := \lceil \log_2(2\nu N / \delta_L)\rceil$ draws and returns $\FAIL$ on timeout. Let $\mathcal{B}_b := \{\sigma((b-1)t+x) : x \in [t]\}$ denote the set of original indices in permuted block $b \in [B]$, and define $M_i := |\Omega_i|$ and $M_{ib} := |\Omega_i \cap \mathcal{B}_b|$. Set
\begin{equation}\label{eq:loadcap}
 \lambda := \ln\frac{2\nu n B}{\delta_L}, \qquad
 K_{\rm cap} := \min\!\left\{t,\ s,\ \left\lceil \frac{st}{N} + \sqrt{\frac{2st\lambda}{N}} + 2\lambda \right\rceil\right\}.
\end{equation}

\begin{lemma}[Uniform hypergeometric marginals and simultaneous block-load cap]\label{lem:shuffle}
Conditioned on any fixed collection of marked sets $\Omega_1,\ldots,\Omega_n \subseteq [n]$:
\begin{enumerate}
\item For every real row $i \in [n]$ and every permuted block $b \in [B]$, $M_{ib}$ follows the identical hypergeometric marginal distribution on the padded population $[N]$:
\begin{equation}\label{eq:hypergeo}
 \Prb(M_{ib} = m \mid \Omega_i) = \frac{\binom{M_i}{m}\binom{N - M_i}{t - m}}{\binom{N}{t}}, \qquad
 \E[M_{ib} \mid \Omega_i] = \frac{M_i t}{N},
\end{equation}
with $\sum_{b=1}^B M_{ib} = M_i$ deterministically.
\item Across up to $\nu$ calls, the combined probability that bounded Fisher--Yates times out or that there exists a call, a real row $i \in [n]$ with $M_i \le s$, and a block $b \in [B]$ satisfying $M_{ib} > K_{\rm cap}$ is at most $\delta_L = \delta/8$.
\item Generating $\sigma$ and permuting the padded key table requires worst-case classical work $W_\sigma = O\bigl(n[h\beta + L\log(2n)]\bigr)$.
\end{enumerate}
\end{lemma}

The proof is given in Appendix~\ref{app:shuffle} (see~\cite{bardenet2015} for general concentration bounds under sampling without replacement). Because padded slots are included in the permutation of $[N]$ and always evaluate to $F_{ij}=0$, every block has exact size $t$ and the identical marginal~\eqref{eq:hypergeo}, even when $t \nmid n$.

\subsection{Dyadic Adaptive Report-All}\label{sec:report}

For each query batch and each permuted key block $b \in [B]$, every active lane searches its local index domain $I_0 = [t]$ (a power of two) to enumerate all $x \in [t]$ with $F_{i_a, j_b(x)} = 1$.

For any dyadic subinterval $I \subseteq [t]$ of length $|I| = 2^q$, one Grover iteration applies the clean-boundary phase oracle~\eqref{eq:clean} followed by local diffusion $2\ket{I}\bra{I} - \mathbb{I}$ on the lane's address register, where $\ket{I} := |I|^{-1/2}\sum_{x \in I}\ket{x}$. We define the interval emptiness test $\AM(I, \eta)$ as follows~\cite{boyer1998}:
\begin{itemize}
\item If $|I| = 1$, verify the single address $x \in I$ classically and return YES iff $F_{i,j_b(x)} = 1$.
\item If $|I| \ge 2$, run up to $R_{\rm AM}(\eta) := \lceil \ln(1/\eta)/\ln(4/3)\rceil$ independent trials. Each trial first draws a uniform address $x \in I$ (using $\log_2 |I|$ fair random bits) and checks $F_{i,j_b(x)}$ classically; if it misses, the lane prepares $\ket{I}$, draws an iteration count $r \in \{0,\ldots,m-1\}$ uniformly using $\lceil \log_2(2\sqrt{|I|})\rceil$ fair random bits where $m := 2^{\lceil \log_2(2\sqrt{|I|})\rceil} \in [2\sqrt{|I|}, 4\sqrt{|I|})$, executes $r$ Grover iterations, measures $x$, and verifies $F_{i,j_b(x)}$ classically. Return YES as soon as any candidate verifies as $1$; otherwise return NO after $R_{\rm AM}(\eta)$ trials.
\end{itemize}
Classical verification fetches $j = j_b(x)$, checks validity and $j \le i$, recomputes $s_{ij}$ and $w_{ij}^\beta$, and evaluates~\eqref{eq:pps} across roles until the first hit or exhaustion, taking $\wtO((h + \mathcal{R})\poly(\beta_{\rm w})) = \wtO(h\poly(\beta_{\rm w}))$ classical bit operations.

The recursive procedure $\Report(I)$ invokes $\AM(I, \eta_v)$ at tree node $v$ corresponding to interval $I$: if NO, it prunes $I$; if YES and $|I| = 1$, it reports $j_b(x)$; if YES and $|I| \ge 2$, it recurses on the left and right halves of $I$. Across all $\nu$ calls, each of the $\nu n B$ real query--block pairs has a binary tree of $2t-1$ potential nodes; we assign every potential node the pre-allocated false-negative budget
\begin{equation}\label{eq:etav}
 \eta_v := \frac{\delta_S}{\nu n B (2t - 1)}.
\end{equation}
Every lane executes $\Report([t])$ with an explicit depth-first stack of $O(\log^2(2t))$ classical bits. In each synchronous round of a query-batch/key-block group, all lanes whose next action is a phase query share a single batched invocation of Subroutine~2 (paused or finished lanes set $c_a = 0$), while lanes whose next action is classical verification execute it on the host. Counting each phase query or classical verification as one step, each lane enforces both a per-block report limit $K_{\rm cap}$, a per-row cumulative distinct-index limit $s$, and the deterministic per-block step limit from Lemma~\ref{lem:report} in Appendix~\ref{app:report}. Reaching a cap with equality continues inspecting remaining intervals; attempting to exceed any cap immediately returns $\FAIL$.

\begin{center}\small
\begin{tabularx}{\linewidth}{@{}rXl@{}}\toprule
\multicolumn{3}{l}{\textbf{Subroutine 4.} Shuffled-block adaptive reporting of marked key indices}\\\midrule
1 & Iterate over permuted key blocks $b \in [B]$ and query batches; initialize active lanes on $I_0 = [t]$. & $\wtO(t)$/group\\
2 & Execute $\Report([t])$ synchronously across lanes via batched Subroutine~2 calls, local diffusion, measurement, and classical verification. & $\wtO(h t^{3/2}\sqrt{K_{\rm cap}+1}\poly(\beta_{\rm w}))$/group\\
3 & Append verified leaf original IDs $j_b(x)$ to per-row lists across blocks. & $\wtO(ns\poly(\beta_{\rm w}))$/call\\
4 & Enforce per-block cap $K_{\rm cap}$, per-row cap $s$, and step cap; return $\FAIL$ upon overflow. & $\wtO(1)$ per update\\\bottomrule
\end{tabularx}
\end{center}

\begin{proposition}[Adaptive reporting completeness, failure bound, and cost]\label{prop:report}
Fix normalizers, hash seeds, and a permutation $\sigma$ of $[N]$.
\begin{enumerate}
\item Subroutine~4 never reports a false positive (every reported index belongs to $\Omega_i$), and across up to $\nu$ calls the probability of at least one false negative at any visited tree node is at most $\delta_S = \delta/8$.
\item On the event that $M_i \le s$ and $M_{ib} \le K_{\rm cap}$ for all real rows $i \in [n]$ and blocks $b \in [B]$, and that no visited node suffers a false negative, Subroutine~4 does not trigger $\FAIL$ and outputs the exact set $\Omega_i$ for every real row $i \in [n]$.
\item The worst-case per-call logical work and logical quantum depth of Subroutine~4 are
\begin{align}\label{eq:searchcost}
 W_S &= \wtO\!\left(\frac{h n^2}{\sqrt{t}} \sqrt{K_{\rm cap} + 1}\, \poly(\beta_{\rm w})\right), \\
 D_S &= \wtO\!\left(\frac{h n^2}{t^{3/2}} \sqrt{K_{\rm cap} + 1}\, \poly(\beta_{\rm w})\right). \notag
\end{align}
\end{enumerate}
\end{proposition}

The proof is given in Appendix~\ref{app:report}. Note that false negatives are undetectable on-the-fly (and therefore controlled solely by $\delta_S$), whereas exceeding $K_{\rm cap}$, $s$, or the step cap is explicitly detected and reported as $\FAIL$.

\section{Main Theorem and Complexity Regimes}\label{sec:theorems}

\subsection{Complete Per-Call Resource Accounting}

All work, quantum depth, and space bounds below refer to a single attention-head invocation; up to $\nu$ invocations share the joint failure probability budget $\delta$.

\begin{enumerate}
\item \emph{Initialization ($W_{\rm init}$).} The classical host reads $Q, K, V$, allocates output buffers, and generates the $n\mathcal{R}$ polynomial hash seeds (each of $O(k b_H)$ bits), incurring $W_{\rm init} = \wtO(n(h+v)\poly(\beta_{\rm w}))$.
\item \emph{Normalization ($W_Z, D_Z$) and permutation ($W_\sigma$).} Subroutine~3 and Lemma~\ref{lem:shuffle} incur $W_Z, D_Z$ as in~\eqref{eq:normalcost} and $W_\sigma = O(n[h\beta + L\log(2n)]) = \wtO(nh\poly(\beta_{\rm w}))$.
\item \emph{Shuffled-block reporting ($W_S, D_S$).} Subroutine~4 incurs $W_S, D_S$ as in~\eqref{eq:searchcost}, which already includes writing at most $s$ distinct original indices per row.
\item \emph{Classical postprocessing ($W_P$).} For each real row $i \in [n]$ and each reported index $j \in \Omega_i$ (at most $s$ indices per row), the host fetches $K_j, V_j$, recomputes $s_{ij}$, $w_{ij}^\beta$, and all $\mathcal{R}$ role indicators and HT weights, computes the forward output~\eqref{eq:forward}, and stores the backward hit records. Once $G$ is provided, the host aggregates all $H$ whole-head backward candidates via~\eqref{eq:numer}--\eqref{eq:backward} and computes pairwise direct-sum Frobenius distances among the $H$ candidates to select $\widehat T_B$. Since $\mathcal{R}$ and $H$ are polylogarithmic in $(2n, 2\nu/\delta, 2/\varepsilon)$, each reported index requires $\wtO((h+v)\poly(\beta_{\rm w}))$ bit operations, and distance comparisons over $H$ candidates of size $O(n(h+v))$ take $\wtO(n(h+v)\poly(\beta_{\rm w}))$ bit operations. Hence $W_P = \wtO(n(h+v)(s+1)\poly(\beta_{\rm w}))$.
\end{enumerate}

Summing all stages yields the per-call logical work and logical quantum depth
\begin{align}
 W &= W_{\rm init} + W_Z + W_\sigma + W_S + W_P \notag\\
   &= \wtO\!\left(\left[\frac{h n^2}{\sqrt{t}} \sqrt{K_{\rm cap} + 1} + n(h+v)(s+1)\right]\poly(\beta_{\rm w})\right), \label{eq:workexplicit}\\
 D^Q &= D_Z + D_S = \wtO\!\left(\frac{h n^2}{t^{3/2}} \sqrt{K_{\rm cap} + 1}\,\poly(\beta_{\rm w})\right). \label{eq:depthexplicit}
\end{align}
On the quantum side, only one coordinate block of $t$ words, per-lane accumulators, lookup ancillas, and arithmetic workspace are resident simultaneously, giving peak logical space $\wtO(t\poly(\beta_{\rm w}))$. On the classical side, storing inputs, outputs, $H$ whole-head candidates, hash seeds, permutation table, streaming row normalizer accumulators, and at most $ns$ reported indices uses $\wtO(n(h+v+s)\poly(\beta_{\rm w}))$ classical bits. Table~\ref{tab:resources} summarizes this breakdown.

\begin{table}[tbp]
\centering
\footnotesize
\setlength{\tabcolsep}{4pt}
\caption{Per-invocation resource breakdown for one causal attention head of length $n$, dimensions $(h,v)$, block width $t$, per-row key cap $s$, block-load cap $K_{\rm cap}$, and working word length $\beta_{\rm w}$. Every non-zero entry carries an implicit factor of $\poly(\beta_{\rm w})$, and $\wtO(\cdot)$ suppresses only factors polynomial in $\log(2n)$, $\log(2\nu/\delta)$, and $\log(2/\varepsilon)$.}
\label{tab:resources}
\begin{tabular}{@{}lllll@{}}\toprule
Stage & Logical work & Quantum depth & Peak QPU space & Classical space \\\midrule
Initialization & $\wtO\bigl(n(h+v)\bigr)$ & $0$ & $0$ & $\wtO\bigl(n(h+v)\bigr)$ \\
Normalization (Subr.~3) & $\wtO\bigl(hn^2/\sqrt{t}\bigr)$ & $\wtO\bigl(hn^2/t^{3/2}\bigr)$ & $\wtO(t)$ & $\wtO(n)$ \\
Permutation (Lem.~\ref{lem:shuffle}) & $\wtO(nh)$ & $0$ & $0$ & $\wtO(nh)$ \\
Block search (Subr.~4) & $\wtO\bigl(hn^2\sqrt{K_{\rm cap}+1}/\sqrt{t}\bigr)$ & $\wtO\bigl(hn^2\sqrt{K_{\rm cap}+1}/t^{3/2}\bigr)$ & $\wtO(t)$ & $\wtO(ns)$ \\
Classical aggregation & $\wtO\bigl(n(h+v)(s+1)\bigr)$ & $0$ & $0$ & $\wtO\bigl(n(h+v+s)\bigr)$ \\\midrule
Total per invocation & Eq.~\eqref{eq:workexplicit} & Eq.~\eqref{eq:depthexplicit} & $\wtO(t)$ & $\wtO\bigl(n(h+v+s)\bigr)$ \\\bottomrule
\end{tabular}
\end{table}

\subsection{Main Theorem and Work--Space Scaling Regimes}

\begin{theorem}[Joint accuracy, work, depth, and space guarantee]\label{thm:accuracy}
Let $\varepsilon_F, \varepsilon_B \in (0,1]$, $\delta \in (0,1)$, and $\nu \ge 1$ be a declared upper bound on the number of attention-head invocations, and let $t \in [1,n]$ be a power of two. Suppose that for every invocation:
\begin{enumerate}
\item Every real query row $i \in [n]$ has at least one strictly positive finite weight ($Z_i^\beta > 0$).
\item Hash seeds are drawn independently of the normalization stage; conditioned on the inputs $(Q,K,V)$, realized normalizers $Z^{(0)}$, forward samples, and upstream gradient $G$, all backward seeds are mutually independent across rows, roles, and candidates and retain their prescribed distributions.
\item The sampling parameters~\eqref{eq:budgets}--\eqref{eq:allcaps} are chosen with statistical tolerances $\tilde\varepsilon_F = \varepsilon_F/2$ and $\tilde\varepsilon_B = \varepsilon_B/2$, and the working word length $\beta_{\rm w}$ satisfies the representation-range and rounding-accuracy requirements of Appendix~\ref{app:numeric} (with overflow triggering $\FAIL$).
\end{enumerate}
Then, with probability at least $1-\delta$, all invocations terminate without returning $\FAIL$ and simultaneously produce finite-precision classical outputs $\widehat Y$ and $\widehat T_B = (\widehat{dQ}, \widehat{dK}, \widehat{dV})$ satisfying~\eqref{eq:accuracy} relative to the finite target $(Y^\beta, T_B^\beta)$ in~\eqref{eq:vjp}. The per-row distinct-key cap satisfies
\begin{equation}\label{eq:sorder_main}
 s = O\!\left(\varepsilon_F^{-2}\ln\frac{2\nu n}{\delta}
   + \varepsilon_B^{-2}\ln\frac{2\nu}{\delta}
   + \ln\frac{2\nu}{\delta}\ln\frac{2n}{\varepsilon_B}\right),
\end{equation}
and every invocation obeys the logical work bound~\eqref{eq:workexplicit}, logical quantum depth bound~\eqref{eq:depthexplicit}, peak logical quantum space $\wtO(t\poly(\beta_{\rm w}))$, and classical bit space $\wtO(n(h+v+s)\poly(\beta_{\rm w}))$.
\end{theorem}

The complete proof, combining the six failure events with the finite-precision perturbation lemma (Lemma~\ref{lem:finite}), is given in Appendix~\ref{app:failure}.

\begin{corollary}[Compressed complexity and work--space regimes]\label{cor:regimes}
Under the assumptions of Theorem~\ref{thm:accuracy}, let $\varepsilon := \min\{\varepsilon_F, \varepsilon_B\}$. Then the single-head logical work and logical quantum depth satisfy
\begin{align}\label{eq:compressed}
 W &= \wtO\!\left(\left[h\left(\frac{n^2}{\sqrt{t}} + \frac{n^{3/2}}{\varepsilon}\right)
       + \frac{n(h+v)}{\varepsilon^2}\right]\poly(\beta_{\rm w})\right), \\
 D^Q &= \wtO\!\left(h\left[\frac{n^2}{t^{3/2}} + \frac{n^{3/2}}{t\varepsilon}\right]\poly(\beta_{\rm w})\right). \notag
\end{align}
In particular, if $h$, $v$, the input norm scales, and $(\varepsilon_F, \varepsilon_B)$ are fixed, and both $\beta_{\rm w}$ and $\log(2\nu/\delta)$ are at most polylogarithmic in $n$, then for any fixed constant $c \ge 0$:
\begin{enumerate}
\item \emph{Wide-block regime.} Whenever $n / \log^c(2n) \le t \le n$, we have $W = \wtO(n^{3/2})$, $D^Q = \wtO(\sqrt{n})$, and peak logical quantum space $\wtO(t)$.
\item \emph{Sublinear-width regime.} Whenever $\sqrt{n} / \log^c(2n) \le t \le n$, we have $W = \wtO(n^{7/4})$, $D^Q = \wtO(n^{5/4})$, and peak logical quantum space $\wtO(t)$.
\end{enumerate}
\end{corollary}

\begin{proof}
By~\eqref{eq:sorder_main}, $s = \wtO(\varepsilon^{-2})$. By~\eqref{eq:loadcap} and $N \ge n$, we have $K_{\rm cap} + 1 = O(st/n + \lambda + 1) = \wtO(t/(n\varepsilon^2) + 1)$, so $\sqrt{K_{\rm cap} + 1} = \wtO(\sqrt{t}/(\sqrt{n}\varepsilon) + 1)$. Substituting this and $s + 1 = \wtO(\varepsilon^{-2})$ into~\eqref{eq:workexplicit} and~\eqref{eq:depthexplicit} yields~\eqref{eq:compressed}. Under the fixed-parameter and polylogarithmic-overhead assumptions, the block-width term obeys $n^2/\sqrt{t} = n^{3/2}\sqrt{n/t}$; substituting $n/t \le \log^c(2n)$ and $\sqrt{n}/t \le \log^c(2n)$ yields the two regimes directly.
\end{proof}

\section{Discussion and Conclusion}\label{sec:discussion}

We have constructed a complete randomized estimator for single-head causal attention forward outputs and local backward gradients, together with a paid-access quantum reporting implementation that accounts for classical loading, reversible routing, uncomputation, normalization, and full classical aggregation. Under fixed head dimensions, input norm scales, and error tolerances---with polylogarithmic $n/t$, working word length $\beta_{\rm w}$, and $\log(2\nu/\delta)$---Theorem~\ref{thm:accuracy} and Corollary~\ref{cor:regimes} establish single-head logical work $\wtO(n^{3/2})$, logical quantum depth $\wtO(\sqrt{n})$, and peak logical quantum space $\wtO(t)$.

Three boundaries clarify what these bounds do and do not establish.

\paragraph{Scope of classical comparison.}
Our $\wtO(n^{3/2})$ logical work bound improves asymptotically over classical pairwise evaluation of the exact same sampling predicate ($\Theta(n^2 h)$ scalar multiply-adds over all $n(n+1)/2$ causal pairs). It does \emph{not} constitute an unconditional separation against all classical approximation algorithms for attention. In particular, when attention score magnitudes are bounded by a constant (for instance, when $q_* k_* / \sqrt{h} = O(1)$ under standard real-valued softmax), classical methods such as bounded-entry polynomial approximation~\cite{alman2023,alman2024} or uniform rejection sampling over admissible keys can achieve subquadratic or near-linear work for comparable forward or backward tasks. Conversely, our statistical guarantees in Theorem~\ref{thm:accuracy} depend on the centered radii $(k_*, v_*, q_*)$ through the error scale $A_*$ rather than requiring an explicit constant bound on the score range $\max_{j \le i} s_{ij} - \min_{j \le i} s_{ij}$ inside the quantum reporting cost. Any fair comparison with classical approximate baselines must therefore fix the same input family (especially whether score ranges grow with $n$), access model, and output norm.

\paragraph{Relation to end-to-end Transformer training.}
Theorem~\ref{thm:accuracy} provides a local guarantee for the attention operator across up to $\nu$ head invocations. Two considerations separate this local bound from wall-clock training speedups:
\begin{enumerate}
\item \emph{Common training costs.} In a full Transformer training step, linear projections, feed-forward layers, parameter-gradient reductions, optimizer updates, and inter-device communication contribute a shared work term $W_{\rm common}$ alongside the attention core; by Amdahl's law, any work reduction applies only to the attention component and must be evaluated in matching cost units. Moreover, logical quantum depth $D^Q$ counts quantum gate layers and does not include serial classical control, measurement readout, or fault-tolerant error-correction overhead.
\item \emph{Training dynamics.} Controlling the local forward and local VJP errors~\eqref{eq:accuracy} at each invocation does not automatically imply that an iterative optimization trajectory (e.g., SGD or AdamW) remains close to the dense exact-attention trajectory over many steps.
\end{enumerate}

\paragraph{Open problems.}
Several concrete mathematical questions remain open: (i) establishing end-to-end deterministic rounding bridges from unquantized real-valued softmax to specific low-precision hardware formats without degrading the polylogarithmic word-length assumption on $\beta_{\rm w}$; (ii) proving matching lower bounds on logical work under the paid classical-access model for full classical attention output $(Y, dQ, dK, dV)$ when score ranges grow with $n$; and (iii) analyzing the stability of multi-step stochastic optimization under local VJP approximations of the form~\eqref{eq:accuracy}.

\bibliographystyle{plainnat}
\bibliography{references}

\appendix
\section[Statistical Proofs]{Moment Bounds and Proofs of Statistical Guarantees}\label{app:stats}

Throughout this appendix, we condition on a fixed realization of inputs $(Q,K,V)$ and normalizers $Z^{(0)}$ satisfying~\eqref{eq:normal}. Expectations for the forward estimator are taken solely over the forward hash seeds. When analyzing the backward estimator, we additionally condition on the forward samples and the upstream gradient $G$, taking expectations solely over the backward hash seeds. When a single real row $i \in [n]$ is fixed, we suppress the subscript $i$, writing $b_j = b_{ij}$, $\alpha = \sum_{j=1}^n b_j \in [1/2,1]$, and $p_j = p_{ij}^\beta = b_j / \alpha$.

\subsection{Single-Role PPS Moment Bounds}

\begin{lemma}[Single-role PPS moments]\label{lem:pps}
Fix a row's inputs, normalizer $Z^{(0)}$, and deterministic feature values $f_j$ fixed prior to drawing the seed for a role with budget $a \ge 1$. Writing $\pi_j$ for the actual discrete inclusion probability in~\eqref{eq:pps} and $\eta_j := A_j - b_j$, we have
\[
 \E[\eta_j] = 0, \qquad |\eta_j| \le \frac{1}{a}, \qquad \E[\eta_j^2] \le \frac{b_j}{a}.
\]
Moreover, if the membership indicators across distinct keys are pairwise independent and $\norm{f_j} \le F$ for all $j$, then
\[
 \E\left\|\sum_{j=1}^n \eta_j f_j\right\|^2 \le \frac{\alpha F^2}{a}.
\]
\end{lemma}

\begin{proof}
If $\pi_j \in \{0,1\}$, then $A_j = b_j$ deterministically and $\eta_j = 0$. If $\pi_j \in (0,1)$, then $b_j > 0$ and $\pi_j \ge a b_j$ by~\eqref{eq:pps}, which implies $b_j < 1/a$. Hence $\E[A_j] = \pi_j (b_j/\pi_j) = b_j$,
\[
 \E[\eta_j^2] = \Var(A_j) = b_j^2 \frac{1 - \pi_j}{\pi_j} \le \frac{b_j^2}{a b_j} = \frac{b_j}{a},
\]
and since $A_j \in \{0, b_j/\pi_j\} \subseteq [0, 1/a]$ and $b_j \in (0, 1/a)$, we have $|\eta_j| \le 1/a$. Under pairwise independence, $\E[\eta_j \eta_k] = 0$ for all $j \ne k$, so
\[
 \E\left\|\sum_{j=1}^n \eta_j f_j\right\|^2
 = \sum_{j=1}^n \E[\eta_j^2]\, \norm{f_j}^2
 \le \frac{F^2}{a} \sum_{j=1}^n b_j
 = \frac{\alpha F^2}{a}. \qedhere
\]
\end{proof}

\subsection{Limited-Independence Hilbert Moment Inequality}

\begin{lemma}[Limited-independence Hilbert moment bound]\label{lem:moment}
Let $\ell \ge 1$ be an integer, and let $X_1,\ldots,X_n$ be $2\ell$-wise independent, zero-mean random vectors in a finite-dimensional Euclidean space satisfying $\norm{X_j} \le L$ almost surely and $\sum_{j=1}^n \E\norm{X_j}^2 \le V_2$. Then
\begin{align}
 \E\left\|\sum_{j=1}^n X_j\right\|^{2\ell}
 &\le \bigl[8(e-1)\ell V_2 + 4\ell^2 L^2\bigr]^\ell, \label{eq:hilbert_mom}\\
 \Prb\!\left\{\left\|\sum_{j=1}^n X_j\right\| > \sqrt{32(e-1)\ell V_2 + 16\ell^2 L^2}\right\}
 &\le 4^{-\ell}. \label{eq:hilbert_tail}
\end{align}
\end{lemma}

\begin{proof}
Expanding $\norm{\sum_j X_j}^{2\ell} = \bigl(\sum_{j,k} \langle X_j, X_k\rangle\bigr)^\ell$ into a sum of coordinate monomials, each monomial involves at most $2\ell$ distinct indices. Hence its expectation depends only on the joint distributions of $2\ell$-tuples and coincides with that of fully independent random vectors having the same marginals. We may therefore assume without loss of generality that $X_1,\ldots,X_n$ are mutually independent.

Let $(X'_1,\ldots,X'_n)$ be an independent copy of $(X_1,\ldots,X_n)$ and let $(\epsilon_1,\ldots,\epsilon_n)$ be independent Rademacher signs ($\Prb(\epsilon_j = \pm 1) = 1/2$). Since $\E[X'_j] = 0$ and $z \mapsto \norm{z}^{2\ell}$ is convex, Jensen's inequality and symmetry of $X_j - X'_j$ give
\[
 \E\left\|\sum_{j=1}^n X_j\right\|^{2\ell}
 \le \E\,\E_\epsilon\left\|\sum_{j=1}^n \epsilon_j (X_j - X'_j)\right\|^{2\ell}.
\]
For any fixed vectors $y_1,\ldots,y_n$, expanding $\bigl(\sum_{j,k} \epsilon_j \epsilon_k \langle y_j, y_k\rangle\bigr)^\ell$ and taking $\E_\epsilon$ annihilates every $2\ell$-tuple of indices in which some index has odd multiplicity. Applying Cauchy--Schwarz $|\langle y_j, y_k\rangle| \le \norm{y_j}\norm{y_k}$ and covering every even-multiplicity $2\ell$-tuple by at least one of the $(2\ell-1)!!$ pairings of $2\ell$ slots yields
\[
 \E_\epsilon\left\|\sum_{j=1}^n \epsilon_j y_j\right\|^{2\ell}
 \le (2\ell - 1)!! \left(\sum_{j=1}^n \norm{y_j}^2\right)^\ell
 \le (2\ell)^\ell \left(\sum_{j=1}^n \norm{y_j}^2\right)^\ell.
\]
Set $T := \sum_{j=1}^n (\norm{X_j}^2 + \norm{X'_j}^2)$, so that $\sum_j \norm{X_j - X'_j}^2 \le 2T$ and $\E[T] \le 2V_2$. Thus
\[
 \E\left\|\sum_{j=1}^n X_j\right\|^{2\ell}
 \le (4\ell)^\ell \E[T^\ell] = \bigl(4\ell \norm{T}_{L^\ell}\bigr)^\ell.
\]
If $L = 0$, then $T = 0$ and~\eqref{eq:hilbert_mom} is trivial. Assume $L > 0$. Since $T$ is a sum of $2n$ independent random variables in $[0, L^2]$ and $e^u \le 1 + (e-1)u$ for $u \in [0,1]$,
\[
 \E\bigl[e^{T/L^2}\bigr]
 \le \prod_{j=1}^n \bigl(1 + (e-1)\E\norm{X_j}^2/L^2\bigr)^2
 \le \exp\!\left(\frac{(e-1)\E[T]}{L^2}\right).
\]
By Markov's inequality, $\Prb\bigl(T - (e-1)\E[T] > x\bigr) \le e^{-x/L^2}$ for every $x \ge 0$. Integrating $U := \max\{0, T - (e-1)\E[T]\}$ gives
\[
 \E[U^\ell] = \int_0^\infty \ell x^{\ell-1} \Prb(U > x)\,dx \le \ell!\, L^{2\ell},
\]
so $\norm{U}_{L^\ell} \le (\ell!)^{1/\ell} L^2 \le \ell L^2$. By Minkowski's inequality,
\[
 \norm{T}_{L^\ell} \le (e-1)\E[T] + \norm{U}_{L^\ell} \le 2(e-1)V_2 + \ell L^2,
\]
which gives~\eqref{eq:hilbert_mom}. Applying Markov's inequality to $\norm{\sum_j X_j}^{2\ell}$ at four times the bracket in~\eqref{eq:hilbert_mom} yields~\eqref{eq:hilbert_tail}.
\end{proof}

\subsection{Proof of Proposition~\ref{prop:forward}}\label{app:forward_proof}

\begin{proof}[Proof of Proposition~\ref{prop:forward}]
Fix one real row $i \in [n]$ in one invocation. Set $f_j := V_j - v_0$, $\bar f := \sum_{j=1}^n p_j f_j = Y^\beta - v_0$, and $F := R_i = \max_{j \le i} \norm{V_j - v_0}$. If $F = 0$, then $V_j = v_0$ for all $j \le i$ and~\eqref{eq:forward} returns $v_0 = Y^\beta$ identically. Assume $F > 0$.

Define $m := \sum_{j=1}^n A_j^F$ and $X := \sum_{j=1}^n (A_j^F - b_j)(f_j - \bar f)$. Since the forward hash is $k$-wise independent with $k = 2\ell_0$, we apply Lemma~\ref{lem:moment} with $\ell = \ell_0$ to $(m - \alpha)/\alpha$ and to $X/(\alpha F)$.
\begin{itemize}
\item For $(m - \alpha)/\alpha$: by Lemma~\ref{lem:pps} and $\alpha \ge 1/2$, we have $V_2 = \frac{1}{\alpha r_F} \le \frac{2}{r_F}$ and $L = \frac{1}{\alpha r_F} \le \frac{2}{r_F}$.
\item For $X/(\alpha F)$: by Lemma~\ref{lem:pps} and the weighted variance identity $\sum_j p_j \norm{f_j - \bar f}^2 = \sum_j p_j \norm{f_j}^2 - \norm{\bar f}^2 \le F^2$, we have
\[
 \sum_{j=1}^n \E\left\|\frac{(A_j^F - b_j)(f_j - \bar f)}{\alpha F}\right\|^2
 \le \frac{1}{\alpha^2 F^2} \cdot \frac{\alpha}{r_F} \sum_{j=1}^n p_j \norm{f_j - \bar f}^2
 \le \frac{1}{\alpha r_F} \le \frac{2}{r_F},
\]
and each summand has norm at most $\frac{2F / r_F}{\alpha F} = \frac{2}{\alpha r_F} \le \frac{4}{r_F}$.
\end{itemize}
Because $64(e-1) < 110$, the squared threshold in~\eqref{eq:hilbert_tail} for both normalized sums is at most
\[
 \frac{110 \ell_0}{r_F} + \frac{256 \ell_0^2}{r_F^2}.
\]
Set $\theta := \tilde\varepsilon_F / (1 + \tilde\varepsilon_F) \in (0, 1/2]$. Since $r_F \ge 112 \ell_0 / \theta^2$, we have
\[
 \frac{110 \ell_0}{r_F} + \frac{256 \ell_0^2}{r_F^2}
 \le \left(\frac{110}{112} + \frac{256 \theta^2}{112^2}\right)\theta^2 < \theta^2.
\]
Thus, with probability at least $1 - 2\cdot 4^{-\ell_0}$, both $|m - \alpha| \le \theta \alpha$ and $\norm{X} \le \theta \alpha F$ hold simultaneously. On this good event, $m \ge \alpha(1-\theta) > 0$, so~\eqref{eq:forward} takes the non-empty branch $\widehat Y - v_0 = \bigl(\sum_j A_j^F f_j\bigr)/m$. Subtracting $\bar f = Y^\beta - v_0$ and using $\sum_j b_j(f_j - \bar f) = 0$ gives $m(\widehat Y - Y^\beta) = X$, whence
\[
 \norm{\widehat Y - Y^\beta} = \frac{\norm{X}}{m} \le \frac{\theta F}{1 - \theta} = \tilde\varepsilon_F F.
\]
Note that the empty-mask case $m = 0$ satisfies $|m - \alpha| = \alpha > \theta \alpha$ and is already covered by the complement of the good event. Taking a union bound over all $\nu n$ real rows yields total failure probability at most $2\nu n 4^{-\ell_0} \le \delta/4$.
\end{proof}

As a remark on~\eqref{eq:pps}, discrete rounding of inclusion probabilities allows positive HT weights strictly smaller than $1/r_F$: for example, if $r_F b_{ij} = 2^{-b_H-1}$, then $\pi_{ij}^F = 2^{-b_H}$ and $A_{ij}^F = 1/(2r_F)$ upon selection. Lemma~\ref{lem:pps} remains valid because $b_{ij}/\pi_{ij}^F \le 1/r_F$.

\subsection{Bias Accumulation of Self-Normalized Backward Estimation}\label{app:bias}

\begin{proposition}[Cross-query bias accumulation on a shared heavy key]\label{prop:bias}
Consider real-valued causal softmax with $h = v = 1$, keys $K_1 = 1$ and $K_j = 0$ ($j \ge 2$), queries $q_1 = 0$ and $q_i = \ln(i-1)$ ($2 \le i \le n$), values $V_j = 0$, and upstream gradients $G_i = 1$ on $m$ distinct rows satisfying $i - 1 \ge 2r'$ (with $G_i = 0$ elsewhere), where $\widehat Z_i = Z_i = \sum_{j \le i}\exp(q_i K_j)$, $\alpha_i = 2/3$, per-row sampling budget $r$ satisfies $r' := r\alpha_i \ge 2$, and hashes are at least $3$-wise independent across keys. If each row estimates $p_{i1}$ by the self-normalized HT ratio $\widehat p_{i1} := A_{i1} / \sum_{j \le i} A_{ij}$ (using either ideal inclusion probabilities or the discrete probabilities~\eqref{eq:pps} with $2^{b_H} \ge n\mathcal{R}$) and forms $\widehat{dV}_1 := \sum_{i=1}^n \widehat p_{i1} G_i$, then
\[
 \E[\widehat{dV}_1] - dV_1 = \Omega(m/r), \qquad \Var(\widehat{dV}_1) = O(m/r).
\]
In particular, whenever $r = o(\sqrt{m})$, the bias exceeds any fixed multiple of $\norm{G}_F = \sqrt{m}$ as well as the standard deviation $O(\sqrt{m/r})$.
\end{proposition}

Note that in this instance $\max_i |q_i| = \ln(n-1)$ grows with $n$.

\begin{proof}
For every $i \ge 2$, $w_{i1} = i-1$ and $w_{ij} = 1$ for $2 \le j \le i$, so $p_{i1} = 1/2$ and $p_{ij} = 1/[2(i-1)]$ for $2 \le j \le i$. With $\alpha_i = 2/3$, we have $b_{i1} = \alpha_i / 2$, so $r b_{i1} = r'/2 \ge 1$ and key~$1$ is selected deterministically with weight $A_{i1} = \alpha_i / 2$. For each light key $2 \le j \le i$, the ideal inclusion probability is $\pi := r' / [2(i-1)] \le 1/4$. Letting $X_i$ be the number of selected light keys in row $i$, dividing numerator and denominator of $\widehat p_{i1}$ by $\alpha_i$ gives
\[
 \widehat p_{i1} = \frac{1/2}{1/2 + X_i / r'}.
\]
Set $z := X_i / r' - 1/2$, so $\E[z] = 0$ and $1 + z > 0$. By Cauchy--Schwarz,
\[
 \E[\widehat p_{i1}] - \frac{1}{2}
 = \frac{1}{2} \E\!\left[\frac{z^2}{1+z}\right]
 \ge \frac{1}{2} \frac{(\E[z^2])^2}{\E[z^2(1+z)]}
 = \frac{1 - \pi}{4(r' + 1 - 2\pi)},
\]
where the last step uses $\E[z^2] = (1-\pi)/(2r')$ and $\E[z^3] = (1-\pi)(1-2\pi)/(2r'^2)$, which match full independence under $3$-wise independence. Under discrete probabilities $\pi' = 2^{-b_H}\lceil 2^{b_H}\pi\rceil$, replacing $r'$ by the effective budget $2(i-1)\pi' \in [r', r'+2)$ leaves $\pi'$ bounded away from $1$ (since $i-1 \ge 2r'$ and $2^{b_H} \ge n\mathcal{R}$), preserving the $\Omega(1/r)$ per-row positive bias.

Summing over the $m$ active rows with $G_i = 1$ gives $\E[\widehat{dV}_1] - dV_1 = \Omega(m/r)$. Since $x \mapsto (1/2)/(1/2 + x)$ is $2$-Lipschitz on $[0,\infty)$ and rows are independent, $\Var(\widehat p_{i1}) \le 4\Var(X_i/r') = O(1/r)$, whence $\Var(\widehat{dV}_1) = O(m/r)$.
\end{proof}

\subsection{Proof of Lemma~\ref{lem:chain}}\label{app:chain_proof}

\begin{proof}[Proof of Lemma~\ref{lem:chain}]
Suppress the row subscript and write $u := 1 - \alpha/2 \in [1/2, 3/4]$, $Z_\ell := 1 - \widehat\alpha_\ell/2$, and $P_k := \prod_{\ell=1}^k Z_\ell$ ($P_0 = 1$). Since the $J-1$ mass roles are mutually independent and $\E[\widehat\alpha_\ell] = \alpha$ by Lemma~\ref{lem:pps}, we have $\E[P_k] = u^k$, whence
\[
 \E[\R_J] = \frac{1}{2}\sum_{k=0}^{J-1} u^k = \frac{1 - u^J}{2(1-u)} = \frac{1 - (1-\alpha/2)^J}{\alpha}.
\]
For each $\ell \in [J-1]$, Lemma~\ref{lem:pps} with $f_j = 1$ gives $v_\ell := \Var(Z_\ell) = \frac{1}{4}\Var(\widehat\alpha_\ell) \le \frac{\alpha}{4 a_\ell}$, and $\zeta_\ell := \E[Z_\ell^2] = u^2 + v_\ell$. Revealing $Z_1,\ldots,Z_{J-1}$ sequentially, the Doob martingale differences of $\R_J$ are
\[
 D_\ell := \E[\R_J \mid Z_1,\ldots,Z_\ell] - \E[\R_J \mid Z_1,\ldots,Z_{\ell-1}]
 = P_{\ell-1} (Z_\ell - u) \frac{1 - u^{J-\ell}}{\alpha}.
\]
By orthogonality of martingale differences and independence of $P_{\ell-1}$ from $Z_\ell$,
\[
 \alpha^2 \Var(\R_J)
 = \sum_{\ell=1}^{J-1} \left(\prod_{m=1}^{\ell-1} \zeta_m\right) v_\ell (1 - u^{J-\ell})^2.
\]
Since $a_\ell \ge 4$, we have $\zeta_\ell \le \zeta_* := (1 - \alpha/2)^2 + \alpha/16$ for all $\ell$. For $\alpha \in [1/2, 1]$, direct expansion gives $1 - \frac{4}{3}\zeta_* = \frac{-4 + 15\alpha - 4\alpha^2}{12} > 0$, so $\frac{4}{3}\zeta_* < 1$. Using $a_\ell \ge r(3/4)^{\ell-1}$ and $(1 - u^{J-\ell})^2 \le 1$,
\[
 \alpha^2 \Var(\R_J)
 \le \frac{\alpha}{4r} \sum_{\ell=1}^{J-1} \left(\frac{4\zeta_*}{3}\right)^{\ell-1}
 \le \frac{\alpha}{4r} \cdot \frac{1}{1 - 4\zeta_*/3}
 = \frac{3\alpha}{r(-4 + 15\alpha - 4\alpha^2)}
 \le \frac{3}{5r},
\]
where the last inequality is equivalent to $(2\alpha - 1)(\alpha - 2) \le 0$ and holds for all $\alpha \in [1/2, 2]$. Finally, $a_\ell \le r(3/4)^{\ell-1} + 4$ gives $U = \sum_{\ell=1}^{J-1} a_\ell \le 4r + 4(J-1)$.
\end{proof}

\subsection{Two-Mask Covariance Lemma and Proof of Proposition~\ref{prop:backward}}\label{app:backward_proof}

\begin{lemma}[Two-mask symmetric covariance variance]\label{lem:covariance}
Fix a row with $\alpha \in [1/2,1]$, and let $|c_j - c_0| \le C_0$ and $\norm{f_j - f_0} \le F_0$ for all $j \le i$. Using two independent data roles $A^{(1)}, A^{(2)}$ (each of budget $r \ge 4$ and at least pairwise independent across keys), define
\[
 N_f := \frac{1}{2} \sum_{j,k=1}^n A_j^{(1)} A_k^{(2)} (c_j - c_k)(f_j - f_k).
\]
Let $\R^{(1)}, \R^{(2)}$ be two independent reciprocal chains constructed via~\eqref{eq:chain}--\eqref{eq:Rdef} with budget $r$, independent of $A^{(1)}, A^{(2)}$. Then $\E[N_f] = \alpha^2 \Cov_p(c,f)$ and
\[
 \Var\!\left(\R^{(1)} \R^{(2)} N_f\right) \le \frac{28 C_0^2 F_0^2}{r}.
\]
\end{lemma}

\begin{proof}
Set $e_j^{(a)} := A_j^{(a)}/\alpha - p_j$ for $a \in \{1,2\}$ and $H_{jk} := \frac{1}{2}(c_j - c_k)(f_j - f_k)$. By independence of the two data roles, $\E[(A_j^{(1)}/\alpha)(A_k^{(2)}/\alpha)] = p_j p_k$, giving $\E[N_f/\alpha^2] = \frac{1}{2}\sum_{j,k} p_j p_k (c_j - c_k)(f_j - f_k) = \Cov_p(c,f)$. Clearly $\norm{H_{jk}} \le 2C_0 F_0$ and $\norm{\Cov_p(c,f)} \le C_0 F_0$.

Expanding $(p_j + e_j^{(1)})(p_k + e_k^{(2)})$ decomposes the centered vector $N_f/\alpha^2 - \Cov_p(c,f)$ into two linear terms $\sum_j e_j^{(1)} (\sum_k p_k H_{jk})$ and $\sum_k e_k^{(2)} (\sum_j p_j H_{jk})$ plus one bilinear term $\sum_{j,k} e_j^{(1)} e_k^{(2)} H_{jk}$. Since $e^{(1)}$ and $e^{(2)}$ are independent and zero-mean, these three terms are pairwise orthogonal in $L^2$. By Lemma~\ref{lem:pps}, each linear term has variance at most $\frac{1}{\alpha r}(2C_0 F_0)^2 = \frac{4 C_0^2 F_0^2}{\alpha r}$, while pairwise independence within each role gives the bilinear variance bound
\[
 \sum_{j,k=1}^n \E\bigl[(e_j^{(1)})^2\bigr]\, \E\bigl[(e_k^{(2)})^2\bigr]\, \norm{H_{jk}}^2
 \le \sum_{j,k=1}^n \frac{p_j}{\alpha r}\cdot\frac{p_k}{\alpha r}\cdot 4 C_0^2 F_0^2
 = \frac{4 C_0^2 F_0^2}{\alpha^2 r^2}.
\]
Hence, using $\alpha \ge 1/2$ and $r \ge 4$,
\[
 \Var(N_f/\alpha^2) \le C_0^2 F_0^2 \left(\frac{8}{\alpha r} + \frac{4}{\alpha^2 r^2}\right) \le \frac{20 C_0^2 F_0^2}{r}.
\]
Now set $U_a := \alpha \R^{(a)}$. By Lemma~\ref{lem:chain}, $\E[U_a] = 1 - (1-\alpha/2)^J \in (0,1]$ and $\Var(U_a) \le 3/(5r)$, so by independence of $U_1, U_2$:
\begin{align*}
 \E[(U_1 U_2)^2] &= \E[U_1^2]\,\E[U_2^2] \le \left(1 + \frac{3}{5r}\right)^2, \\
 \Var(U_1 U_2) &= \E[U_1^2]\,\E[U_2^2] - (\E[U_1]\,\E[U_2])^2 \le \frac{6}{5r} + \frac{9}{25r^2}.
\end{align*}
For an independent random scalar $U$ and random vector $X$, $\Var(UX) = \E[U^2]\Var(X) + \Var(U)\norm{\E X}^2$. Taking $U = U_1 U_2$ and $X = N_f / \alpha^2$ with $r \ge 4$ yields
\[
 \Var\!\left(\R^{(1)}\R^{(2)} N_f\right)
 \le \frac{C_0^2 F_0^2}{r}\left[20\left(1 + \frac{3}{20}\right)^2 + \frac{6}{5} + \frac{9}{100}\right]
 = \frac{27.74\, C_0^2 F_0^2}{r} \le \frac{28 C_0^2 F_0^2}{r}. \qedhere
\]
\end{proof}

\begin{proof}[Proof of Proposition~\ref{prop:backward}]
Let $dK^{(i)}$ and $dV^{(i)}$ denote the contribution of row $i \in [n]$ to $dK$ and $dV$ in~\eqref{eq:vjp}, and let $\widetilde{dK}^{(i)}$ and $\widetilde{dV}^{(i)}$ be the corresponding contributions in~\eqref{eq:backward}. By independence of the two data roles and two reciprocal chains within row $i$,
\begin{align*}
 \E[\widetilde{dQ}_i] &= \bigl[1 - (1 - \alpha_i/2)^J\bigr]^2 dQ_i, \\
 \E[\widetilde{dK}^{(i)}] &= \bigl[1 - (1 - \alpha_i/2)^J\bigr]^2 dK^{(i)}, \\
 \E[\widetilde{dV}^{(i)}] &= \bigl[1 - (1 - \alpha_i/2)^J\bigr] dV^{(i)}.
\end{align*}
We bound the three per-row variance contributions:
\begin{itemize}
\item For $\widetilde{dQ}_i$: apply Lemma~\ref{lem:covariance} with $c_0 = G_i^\top v_0$, $C_0 = v_* \norm{G_i}$, $f_\ell = K_\ell$, $f_0 = k_0$, and $F_0 = k_*$, then divide by $h$, giving $\Var(\widetilde{dQ}_i) \le 28 v_*^2 k_*^2 \norm{G_i}^2 / (h r_B)$.
\item For $\widetilde{dK}^{(i)}$: apply Lemma~\ref{lem:covariance} once with the vector-valued feature $f_\ell = \mathbf{e}_\ell \in \mathbb{R}^n$ (the $\ell$-th standard basis vector), $f_0 = 0$, and $F_0 = 1$. The $j$-th coordinate of $\R_i^{(1)}\R_i^{(2)} N_f$ equals $\widehat C_i(e_j)$, and $\widetilde{dK}^{(i)}$ is its outer product with $q_i / \sqrt{h}$. Since the Frobenius norm of a rank-one outer product equals the product of the Euclidean norms of its factors, $\Var(\widetilde{dK}^{(i)}) \le 28 v_*^2 \norm{q_i}^2 \norm{G_i}^2 / (h r_B)$.
\item For $\widetilde{dV}^{(i)}$: write $X_i := \sum_{j=1}^n \frac{A_{ij}^{(1)} + A_{ij}^{(2)}}{2\alpha_i} \mathbf{e}_j \in \mathbb{R}^n$. Then $\widetilde{dV}^{(i)}$ is the outer product of $\alpha_i \R_i^{(1)} X_i$ with $G_i$. By Lemma~\ref{lem:pps} and independence of $A^{(1)}, A^{(2)}$, $\Var(X_i) \le \frac{1}{2\alpha_i r_B} \le \frac{1}{r_B}$, while $\norm{\E X_i}^2 = \sum_j p_{ij}^2 \le 1$. Multiplying by the independent factor $U_1 = \alpha_i \R_i^{(1)}$ (with $\E[U_1^2] \le 1 + \frac{3}{5r_B}$ and $\Var(U_1) \le \frac{3}{5r_B}$) and using $r_B \ge 80 \ge 4$ yields $\Var(\alpha_i \R_i^{(1)} X_i) \le (1 + \frac{3}{20} + \frac{3}{5})/r_B = 1.75/r_B \le 2/r_B$, hence $\Var(\widetilde{dV}^{(i)}) \le 2\norm{G_i}^2 / r_B$.
\end{itemize}
Summing the three blocks for row $i$ and noting $28 \le 32 \le 64$ in~\eqref{eq:Astar} gives
\[
 \Var(\widetilde{dQ}_i) + \Var(\widetilde{dK}^{(i)}) + \Var(\widetilde{dV}^{(i)})
 \le \frac{\norm{G_i}^2}{r_B}\left[2 + \frac{28 v_*^2(k_*^2 + \norm{q_i}^2)}{h}\right]
 \le \frac{A_*^2 \norm{G_i}^2}{r_B}.
\]
Conditioned on inputs, normalizers, and $G$, the centered row contributions are independent across $i \in [n]$, so summing over $i$ yields the first inequality in~\eqref{eq:fullmom}.

For the bias, since $1 - [1 - (1-\alpha_i/2)^J]^2 \le 2(1-\alpha_i/2)^J \le 2(3/4)^J$ and $\norm{\Cov_{p_i}(c_i, f)} \le C_0 F_0$, the direct-sum bias norm of row $i$ is at most
\[
 (3/4)^J \norm{G_i} \sqrt{1 + \frac{4 v_*^2(k_*^2 + \norm{q_i}^2)}{h}}
 \le (3/4)^J A_* \norm{G_i}.
\]
Summing over $i \in [n]$ by the triangle inequality and Cauchy--Schwarz ($\sum_{i=1}^n \norm{G_i} \le \sqrt{n}\norm{G}_F$) establishes the second inequality in~\eqref{eq:fullmom}.

Finally, if $G = 0$, then every candidate and $T_B^\beta$ are identically zero. Assume $\norm{G}_F > 0$. By~\eqref{eq:back_params}, $(3/4)^J \sqrt{n} \le \tilde\varepsilon_B / 64$, so $\norm{\E[\widetilde T_B] - T_B^\beta}_{\oplus F} \le \tilde\varepsilon_B A_* \norm{G}_F / 64$. By Chebyshev's inequality,
\[
 \Prb\!\left\{\norm{\widetilde T_B - T_B^\beta}_{\oplus F} > \frac{\tilde\varepsilon_B A_* \norm{G}_F}{3}\right\}
 \le \frac{1}{r_B \tilde\varepsilon_B^2 (1/3 - 1/64)^2}
 \le \frac{36864}{80 \cdot 3721} < \frac{1}{8}.
\]
Let $N_{\rm bad}$ be the number of the $H$ independent candidates violating this radius. Applying the exponential Markov inequality with parameter $\ln 7$ yields
\[
 \Prb(N_{\rm bad} \ge H/2)
 \le \E\bigl[7^{N_{\rm bad} - H/2}\bigr]
 \le \left(\frac{7/8 + (1/8)\cdot 7}{\sqrt{7}}\right)^H
 = \left(\frac{7}{16}\right)^{H/2} \le \frac{\delta}{4\nu}. \qedhere
\]
\end{proof}

\subsection{Proof of Lemma~\ref{lem:counts}}\label{app:counts_proof}

\begin{proof}[Proof of Lemma~\ref{lem:counts}]
Fix a real row $i \in [n]$. Each role $\xi$ draws an independent random polynomial of degree at most $k-1$ over $\mathbb{F}_{2^{b_H}}$, encoding distinct original key indices $j \in [n]$ as distinct field elements (possible since $2^{b_H} \ge n\mathcal{R} \ge n$). By polynomial interpolation, for each fixed role $\xi$, the hash evaluations $(H_{i,\xi}(j))_{j \in S}$ on any subset $S \subseteq [n]$ of size at most $k$ are mutually independent and uniform over $\{0,\ldots,2^{b_H}-1\}$. Because distinct roles use independent seeds, the role-hash vectors $\bigl((H_{i,\xi}(j))_{\xi}\bigr)_{j \in S}$ are mutually independent across $j \in S$. Since the union indicator $F_{ij} = \ind\{\exists \xi : F_{ij}^\xi = 1\}$ depends only on key $j$'s hash vector, the indicators $(F_{ij})_{j=1}^n$ are $k$-wise independent with $k = 2\ell_0$.

For any role $\xi$ of budget $a_\xi$,~\eqref{eq:pps} gives $\sum_{j=1}^n \pi_{ij}^\xi \le a_\xi \alpha_i + n 2^{-b_H} \le a_\xi + n 2^{-b_H}$. Summing over all $\mathcal{R} = 1 + 2HJ$ roles and using $2^{b_H} \ge n\mathcal{R}$ yields
\[
 \E|\Omega_i|
 = \sum_{j=1}^n \Prb(F_{ij} = 1)
 \le \sum_{\xi} \sum_{j=1}^n \pi_{ij}^\xi
 \le r_F + 2H(r_B + U) + n\mathcal{R} 2^{-b_H}
 \le r_F + 2H(r_B + U) + 1 = \mu.
\]
The centered variables $X_j := F_{ij} - \E[F_{ij}]$ satisfy $|X_j| \le 1$, $\sum_j \E[X_j^2] \le \E|\Omega_i| \le \mu$, and $2\ell_0$-wise independence. Applying Lemma~\ref{lem:moment} with $\ell = \ell_0$, $V_2 = \mu$, $L = 1$, and $32(e-1) < 55$ gives
\[
 \Prb\!\left\{|\Omega_i| > \mu + \sqrt{55\ell_0 \mu + 16\ell_0^2}\right\} \le 4^{-\ell_0}.
\]
Since $|\Omega_i| \le n$ deterministically, $\Prb\{|\Omega_i| > s\} \le 4^{-\ell_0}$. Taking a union bound over all $\nu n$ real rows yields $\nu n 4^{-\ell_0} \le \delta/8 = \delta_C$. Finally, by~\eqref{eq:chainmom}, $\mu \le r_F + 10 H r_B + 8 H(J-1) + 1$, and~\eqref{eq:allcaps} implies $s = O(\mu + \ell_0)$. Substituting~\eqref{eq:budgets} and noting that $\ln(2\nu/\delta) \ge \ln 2$ and $\ln(2n/\tilde\varepsilon_B) \ge \ln 2$ absorb all ceiling constants yields~\eqref{eq:sorder}.
\end{proof}

\section[Batched Lookup Proof]{Proof of Lemma~\ref{lem:lookup} (Batched Reversible Lookup)}\label{app:lookup}

\begin{proof}[Proof of Lemma~\ref{lem:lookup}]
We first verify correctness on an arbitrary computational basis state $\ket{\bm J}\ket{\bm Y}\ket{0}_{\rm aux}$. In Step~1, formatting creates $t$ response packets $(x, \mathsf{A}, 0, D_x)$ and $t$ request packets $(J_a, \mathsf{Q}, Y_a, 0)$. Because the sort key in Step~2 orders primarily by address and places type $\mathsf{Q}$ before type $\mathsf{A}$, every request packet with address $x$ lands strictly to the left of the unique response packet with address $x$, with no packet of a different address in between.

In Step~3, we prove by induction on $k \ge 0$ the invariant: in layer $P^{[k]}$, position $r \in [2t]$ holds flag~$1$ and data $D_x$ (where $x$ is the address of position $r$) if and only if the unique response packet for address $x$ lies in $[r, r + 2^k - 1]$; otherwise it holds flag~$0$ and data~$0$. The base case $k = 0$ holds because only response positions are initialized with flag~$1$ and $D_x$. Assuming the invariant at layer $k$, consider position $r$ at layer $k+1$:
\begin{itemize}
\item If the response for address $x$ lies in $[r, r+2^k-1]$, then position $r$ already has flag~$1$ in layer $k$, so layer $k+1$ copies $(1, D_x)$ directly.
\item If the response lies in $[r+2^k, r+2^{k+1}-1]$, then position $r$ has flag~$0$ in layer $k$, while position $r+2^k$ has address $x$ (by sortedness, since $r$ and the response share address $x$) and has flag~$1$ and data $D_x$ in layer $k$; hence layer $k+1$ copies $(1, D_x)$ from position $r+2^k$.
\item Otherwise, neither position $r$ nor position $r+2^k$ (when it has address $x$) has flag~$1$ in layer $k$, so layer $k+1$ remains $(0,0)$.
\end{itemize}
After $k_{\max} = \lceil \log_2(2t)\rceil$ layers, $2^{k_{\max}} \ge 2t$, so every request packet has obtained $D_{J_a}$ in layer $k_{\max}$ and Step~4 XORs $D_{J_a}$ into its target field $Y_a$.

Because Step~3 writes exclusively into fresh layer registers and Step~4 modifies only the request target fields (leaving addresses, types, and all propagation layers untouched), running Step~3 in reverse erases every propagation layer back to $\ket{0}$. Because the sorting network keys depend only on $(\text{address}, \text{type})$ and not on target fields, running each comparator in reverse---first undoing the conditional swap using the recorded swap bit, then recomparing the restored keys to uncompute the swap bit---restores the exact pre-sort packet order and resets all swap bits to $\ket{0}$. Unformatting and unloading $D_1,\ldots,D_t$ leaves $\ket{\bm J}\bigl(\bigotimes_{a=1}^t \ket{Y_a \oplus D_{J_a}}\bigr)\ket{0}_{\rm aux}$. Linearity extends this action to arbitrary superpositions.

For the resource bounds, a bitonic sorting network on $2t$ packets uses $O(t\log^2(2t))$ comparators in $O(\log^2(2t))$ stages~\cite{beals2013}. Each packet occupies $O(w + \log(2t)) = O(w)$ qubits (since $w \ge \lceil \log_2(2n)\rceil$ and $t \le n$), so each comparator performs $O(w)$ gates in depth $O(\log(2t) + \log(w+1))$ using logarithmic-depth reversible comparison and balanced fan-out trees. The $\lceil\log_2(2t)\rceil$ propagation layers use $O(tw\log(2t))$ gates, $O(\log(2t)[\log(2t)+\log(w+1)])$ depth, and $O(tw\log(2t))$ qubits. Comparator swap history occupies $O(t\log^2(2t))$ qubits; because $t \le n$ implies $\log_2(2t) \le \log_2(2n) \le w$, this is absorbed into $O(tw\log(2t))$. Summing all five steps establishes~\eqref{eq:localcost}.
\end{proof}

\section[Clean-Boundary Oracle Proof]{Proof of Lemma~\ref{lem:clean} (Clean-Boundary Phase Query)}\label{app:clean}

\begin{proof}[Proof of Lemma~\ref{lem:clean}]
Fix the classical data $D$, normalizers, hash seeds, and activity bits $(c_a)_{a=1}^t$. On any computational basis address tuple $\ket{\bm J}$, the forward evaluation circuit $E$ acts as
\[
 E \ket{\bm J}\ket{0}_{\rm aux} = \ket{\bm J}\ket{\chi_D(\bm J)},
\]
where $\chi_D(\bm J)$ stores each lane's predicate bit $F_{i_a, j(J_a)}$ together with all intermediate arithmetic and role-counter registers. Applying $Z_{\rm act}$ multiplies the basis state by $(-1)^{\sum_{a=1}^t c_a F_{i_a, j(J_a)}}$ without altering any computational-basis bit. Executing $E^\dagger$ therefore uncomputes $\ket{\chi_D(\bm J)}$ back to $\ket{0}_{\rm aux}$, yielding~\eqref{eq:clean}. By linearity, on the subspace with shared ancillas in $\ket{0}_{\rm shared}$, the operator $E^\dagger Z_{\rm act} E$ equals $\bigotimes_{a=1}^t O_a^{c_a}$ and leaves any local lane control registers untouched.

For part~(2), lanes are initialized independently in a product state. Suppose at a query boundary, conditioned on the classical transcript so far, the state has the form
\[
 \ket{D} \otimes \ket{0}_{\rm shared} \otimes \bigotimes_{a=1}^t \ket{\psi_a},
\]
where $\ket{\psi_a}$ includes lane $a$'s address and local control registers. Applying~\eqref{eq:clean} maps each factor $\ket{\psi_a}$ independently via $O_a^{c_a}$ (and acts as identity when $c_a = 0$), preserving the product form and keeping $\ket{0}_{\rm shared}$ unentangled. Local diffusion operators act within individual factors, and a projective measurement on a single lane collapses only that lane's factor while leaving all other factors unchanged. Updating classical control parameters before the next round preserves the invariant inductively across the entire adaptive schedule.

For part~(3), Step~1 of Subroutine~2 calls Subroutine~1 once and performs $t$ causal comparisons in $O(G_L + t\log(2n))$ work. Step~2 executes $h$ rounds of~\eqref{eq:mac}, invoking $L_D$ and $L_D^\dagger$ $h$ times ($O(hG_L)$ gates) plus $th$ reversible multiply-adds ($\wtO(th\poly(\beta_{\rm w}))$ work, depth $\wtO(h\poly(\beta_{\rm w}))$). Step~3 computes $t$ finite scores and weights in $\wtO(t\poly(\beta_{\rm w}))$ work and $\wtO(\poly(\beta_{\rm w}))$ depth. In Step~4, there are $\mathcal{R} = 1 + 2HJ = \wtO(1)$ roles, each evaluating a degree-$(k-1)$ polynomial over $\mathbb{F}_{2^{b_H}}$ ($k = \wtO(1)$, $b_H = O(\log(2n\mathcal{R}))$) and an exact integer product comparison on $O(\beta_{\rm w})$-bit operands, contributing $\wtO(t\poly(\beta_{\rm w}))$ work and $\wtO(\poly(\beta_{\rm w}))$ depth. Step~5 doubles the cost. Since $G_L = O(tw\log^2(2t))$ with $w = O(\beta + \log(2n)) \le O(\beta_{\rm w})$ and peak lookup space is $O(tw\log(2t))$ plus $O(t\poly(\beta_{\rm w}))$ lane workspace, the stated bounds follow.
\end{proof}

\section[Normalization Proof]{Proof of Proposition~\ref{prop:normal} (Blockwise Normalization)}\label{app:normal}

\begin{proof}[Proof of Proposition~\ref{prop:normal}]
Split the normalization failure budget evenly as $\delta_M = \delta_A = \delta_N / 2 = \delta / 16$. Across up to $\nu$ calls, there are at most $\nu n B$ real query--block pairs $(i,b)$ with $i \in [n]$ and $b \in [B]$.

\paragraph{Step 1: Bounded-time maximum finding.}
For each active pair $(i,b)$, assign weight $0$ to invalid or non-causal slots and initialize the candidate uniformly over the power-of-two block $[t]$ ($\log_2 t$ fair random bits). By~\cite{durr1996}, a bounded-time D\"urr--H\o yer run performs $O(\sqrt{t})$ batched weight-comparison queries and finds a true block maximum with probability at least $1/2$, verifying every candidate update classically. Let $B_t = \poly(t)$ be a deterministic upper bound on the number of internal random-integer draws made in one bounded-time run. Implement each draw from $\{0,\ldots,m-1\}$ by sampling $\lceil \log_2 m\rceil$ fair random bits and rejecting out-of-range values, with at most $\lceil \log_2(4B_t)\rceil$ attempts per draw (aborting the run and returning the best verified candidate on timeout). Each draw times out with probability at most $1/(4B_t)$, so by a union bound over at most $B_t$ draws, one run still achieves the true block maximum with probability at least $1/2 - 1/4 = 1/4$. Repeating independently
\[
 R_M := \left\lceil \frac{\ln(\nu n B / \delta_M)}{\ln(4/3)} \right\rceil
\]
times and keeping the largest verified candidate ensures that the probability of missing the true maximum in any of the at most $\nu n B$ pairs is at most $\nu n B (3/4)^{R_M} \le \delta_M$.

\paragraph{Step 2: Quantized relative sum and batched controlled QAE.}
Condition on the event that all block maxima $m_{ib}$ are exact. Blocks with $m_{ib} = 0$ have all weights zero and are skipped exactly. Fix an active pair $(i,b)$ with $m_{ib} > 0$, and write $z := z_{ib}$ and $z' := \sum_{j \in \mathcal{B}_b} X_{ij} / 2^{b_e}$ from~\eqref{eq:quantized_weights}. Because a maximum slot achieves $X_{ij} = 2^{b_e}$, we have $z' \ge 1$. Taking $b_e := \lceil \log_2(t/\rho)\rceil$, the floor operation satisfies
\[
 0 \le z - z' \le t 2^{-b_e} \le \rho, \qquad
 (1 - \rho) z \le z' \le z.
\]
For a query batch and key block $b$, consider any computational basis state $\ket{x, u, y}$ of active lane $a$, where $x \in [t]$, $u \in \{0,\ldots,2^{b_e}-1\}$, and $y \in \{0,1\}$. Computing $w_{i_a, j(x)}^\beta$ via the batched lookup and MAC circuits, XORing $\ind\{(u+1)m_{i_a,b} \le 2^{b_e} w_{i_a, j(x)}^\beta\} = \ind\{u < X_{i_a, j(x)}\}$ into $y$, and uncomputing the weight and lookup ancillas maps $\ket{x,u,y}\ket{0}_{\rm shared} \mapsto \ket{x,u,y\oplus \ind\{u < X_{i_a, j(x)}\}}\ket{0}_{\rm shared}$ independently across lanes. Composing with Hadamard gates on $(x,u)$ yields a state-preparation unitary acting on the $\ket{0}_{\rm shared}$ subspace as $P = \bigotimes_{a=1}^t P_a$ (with $P_a = I$ on inactive lanes), and $P^\dagger$ acts as $\bigotimes_{a=1}^t P_a^\dagger$.

Starting from $\ket{0}$, $P_a$ prepares a good-flag probability $p = z'/t \ge 1/t$. Define the local reflections $S_\chi := I - 2\Pi_\chi$ (reflecting the $y=1$ subspace) and $S_0 := 2\ket{0}\bra{0} - I$ on lane $a$'s preparation registers, so the Brassard--H\o yer--Mosca--Tapp (BHMT) Grover operator is $\mathcal{Q}_a := P_a S_0 P_a^\dagger S_\chi$~\cite{brassard2002}. For controlled powers in phase estimation, each lane $a$ uses its own phase-estimation qubit $q_{a,k}$ to control its local reflections $c\text{-}S_\chi$ and $c\text{-}S_0$, while $P^\dagger$ and $P$ are applied globally across the batch. When $q_{a,k} = 0$, lane $a$ experiences $P_a I P_a^\dagger I = I$; when $q_{a,k} = 1$, it experiences $\mathcal{Q}_a$. By linearity, this implements $\bigotimes_{a=1}^t (\mathrm{ctrl}\text{-}\mathcal{Q}_a^{2^k})$ using $2 \cdot 2^k$ batched calls to $P / P^\dagger$ while keeping shared ancillas in $\ket{0}_{\rm shared}$ at every step.

Let $m_A$ be the smallest power of two satisfying $m_A \ge 26 \sqrt{t} / \rho$. By~\cite[Theorem~12]{brassard2002}, a single QAE run uses $2(m_A - 1)$ batched calls to $P / P^\dagger$ and outputs $\widehat p$ satisfying, with probability at least $8/\pi^2$,
\[
 |\widehat p - p|
 \le \frac{2\pi\sqrt{p(1-p)}}{m_A} + \frac{\pi^2}{m_A^2}
 \le \left(\frac{2\pi}{26} + \frac{\pi^2 \rho}{676}\right)\rho p
 < \frac{\rho}{2} p,
\]
using $p \ge 1/t$ and $\rho \le 1/32$. Converting the measured phase to a non-negative finite number with absolute error at most $\rho / (2t) \le \rho p / 2$ yields total relative error at most $\rho$. Repeating QAE sequentially $R_A$ times (reusing the same quantum registers), where $R_A$ is the least positive odd integer satisfying
\[
 \exp\!\left[-2 R_A \left(\frac{8}{\pi^2} - \frac{1}{2}\right)^2\right] \le \frac{\delta_A}{\nu n B},
\]
and taking the classical median multiplied by $t$ gives $\widehat z_{ib}$. By Hoeffding's inequality and a union bound over at most $\nu n B$ pairs, $(1-\rho)z' \le \widehat z_{ib} \le (1+\rho)z'$ holds simultaneously for all active pairs with probability at least $1 - \delta_A$.

\paragraph{Step 3: Streaming merge and resource bounds.}
On the intersection of the two good events (probability at least $1 - \delta_M - \delta_A = 1 - \delta_N$), every non-zero block satisfies $(1-\rho)^2 z_{ib} \le \widehat z_{ib} \le (1+\rho) z_{ib}$, while $\sum_{b=1}^B m_{ib} z_{ib} = Z_i^\beta > 0$. Computing each block product $m_{ib}\widehat z_{ib}$ and streaming it into row $i$'s running accumulator with relative rounding error at most $\eta_r := \rho / [4(B+1)]$ per non-zero operation (requiring $O(\log(B/\rho + 2))$ relative guard bits) subjects each term to at most $B$ roundings (and at most $2B$ if rescaled). Since $(1+\eta_r)^{2B} \le e^{\rho/2} \le 1 + \rho$ and $(1-\eta_r)^{2B} \ge 1 - \rho/2 \ge 1 - \rho$ for $\rho \le 1/32$,
\[
 (1-\rho)^3 Z_i^\beta \le \widehat Z_i \le (1+\rho)^2 Z_i^\beta.
\]
For $\rho \le 1/32$, $(31/32)^3 > 0.909 > 2/3$ and $(33/32)^2 < 1.064 < 4/3$, so $0 < \frac{2}{3} Z_i^\beta \le \widehat Z_i \le \frac{4}{3} Z_i^\beta < \infty$. Setting $Z_i^{(0)} = \frac{3}{2}\widehat Z_i$ satisfies~\eqref{eq:normal} and passes the check in Step~4 of Subroutine~3, so $\Prb(\mathcal{G}_N^c) \le \delta_N$.

Each of the $B^2 = O(n^2/t^2)$ query-batch/key-block groups executes $O((R_M + R_A/\rho)\sqrt{t}) = \wtO(\sqrt{t})$ batched queries, each costing $\wtO(th\poly(\beta_{\rm w}))$ work and $\wtO(h\poly(\beta_{\rm w}))$ quantum depth by Lemma~\ref{lem:clean}. Multiplying by $B^2$ and adding the $\wtO(nB\poly(\beta_{\rm w}))$ classical streaming merge cost yields~\eqref{eq:normalcost}.
\end{proof}

\section[Permutation Proof]{Proof of Lemma~\ref{lem:shuffle} (Random Permutation and Block Load)}\label{app:shuffle}

\begin{proof}[Proof of Lemma~\ref{lem:shuffle}]
Fix $\Omega_1,\ldots,\Omega_n \subseteq [n]$ and draw $\sigma$ uniformly at random from the symmetric group on $[N]$. For any fixed block $b \in [B]$, the block set $\mathcal{B}_b = \{\sigma((b-1)t+x) : x \in [t]\}$ is a uniformly random $t$-element subset of $[N]$. Counting $t$-subsets that intersect $\Omega_i$ in exactly $m$ elements gives~\eqref{eq:hypergeo}, with mean $\mu_i := M_i t / N$, and $\sum_{b=1}^B M_{ib} = |\Omega_i| = M_i$ deterministically since the blocks partition $[N]$.

Let $X := M_{ib}$. For any $z \ge 0$, expanding $(1+z)^X$ in binomial coefficients and using the falling factorial $(a)_r := a(a-1)\cdots(a-r+1)$ gives
\[
 \E\bigl[(1+z)^X \mid \Omega_i\bigr]
 = \sum_{r=0}^t z^r \E\!\left[\binom{X}{r} \,\Big|\, \Omega_i\right]
 = \sum_{r=0}^t z^r \binom{t}{r} \frac{(M_i)_r}{(N)_r}
 \le \left(1 + \frac{M_i z}{N}\right)^t,
\]
because $\frac{M_i - u}{N - u} \le \frac{M_i}{N}$ for all $0 \le u < r$ (as $M_i \le n \le N$). Setting $z = e^\theta - 1$ for $0 < \theta < 3$ and using $\ln(1+y) \le y$ and $\frac{2}{(m+2)!} \le 3^{-m}$ for $m \ge 0$,
\[
 \ln \E\bigl[e^{\theta(X - \mu_i)} \mid \Omega_i\bigr]
 \le \mu_i (e^\theta - 1 - \theta)
 \le \frac{\mu_i \theta^2}{2(1 - \theta/3)}.
\]
If $\mu_i = 0$, then $X = 0$ almost surely. If $\mu_i > 0$, applying the exponential Markov inequality with $\theta = \frac{x}{\mu_i + x/3} \in (0,3)$ for any $x > 0$ yields
\[
 \Prb(X \ge \mu_i + x \mid \Omega_i)
 \le \exp\!\left(-\frac{x^2}{2(\mu_i + x/3)}\right).
\]
Choosing $x := \sqrt{2\mu_i \lambda} + 2\lambda$ satisfies $x^2 = 2\mu_i\lambda + 4\lambda\sqrt{2\mu_i\lambda} + 4\lambda^2 > 2\mu_i\lambda + \frac{2}{3}\lambda x$, so the exponent is at most $-\lambda$. Whenever $M_i \le s$, we have $\mu_i \le st/N$ and $X \le \min\{t,s\}$ deterministically, so $\Prb(M_{ib} > K_{\rm cap} \mid \Omega_i) \le e^{-\lambda}$ for $K_{\rm cap}$ in~\eqref{eq:loadcap}. Summing over all at most $\nu n B$ real row--block pairs gives load-overflow probability at most $\nu n B e^{-\lambda} = \delta_L / 2$.

To generate $\sigma$ via bounded Fisher--Yates shuffling, each of the $N-1$ steps draws a uniform integer from the remaining $m \in \{2,\ldots,N\}$ slots by sampling $\lceil \log_2 m\rceil$ fair random bits and rejecting out-of-range values (acceptance probability $> 1/2$), with at most $L = \lceil \log_2(2\nu N / \delta_L)\rceil$ attempts per step and $\FAIL$ on timeout. Coupled on the same fair coin stream, the bounded and unbounded permutations agree identically whenever no timeout occurs. The timeout probability across up to $\nu$ calls is at most $\nu (N-1) 2^{-L} \le \delta_L / 2$. Adding the two failure probabilities gives at most $\delta_L$. Generating the random bits takes $O(NL\log(2N))$ bit operations and permuting the key table takes $O(N h\beta)$ bit operations; since $N < 2n$, the worst-case work is $W_\sigma = O(n[h\beta + L\log(2n)])$.
\end{proof}

\section[Adaptive Reporting Proof]{Proof of Proposition~\ref{prop:report} (Dyadic Adaptive Reporting)}\label{app:report}

\begin{lemma}[Single-interval emptiness test $\AM$]\label{lem:anymark}
For a dyadic interval $I \subseteq [t]$ of length $L = |I|$ and failure parameter $\eta \in (0,1)$, $\AM(I,\eta)$ performs at most $O(R_{\rm AM}(\eta)\sqrt{L})$ steps (counting each phase query or classical verification as one step), never returns a false positive, and if $I$ contains at least one marked index, returns NO with probability at most $\eta$.
\end{lemma}

\begin{proof}
If $L = 1$, classical verification decides $F_{ij}$ deterministically in one step. Assume $L \ge 2$ and let $M \ge 1$ be the number of marked indices in $I$. If $M > L/2$, the initial uniform sample in each trial already succeeds with probability $M/L > 1/2$. If $1 \le M \le L/2$, write $\sin^2\theta = M/L \in [1/L, 1/2]$. By~\cite{boyer1998}, choosing the Grover iteration count $r$ uniformly in $\{0,\ldots,m-1\}$ succeeds with average probability
\[
 \frac{1}{m} \sum_{r=0}^{m-1} \sin^2\bigl((2r+1)\theta\bigr)
 = \frac{1}{2} - \frac{\sin(4m\theta)}{4m\sin(2\theta)}.
\]
With $m = 2^{\lceil \log_2(2\sqrt{L})\rceil} \in [2\sqrt{L}, 4\sqrt{L})$ and $\sin(2\theta) = 2\sqrt{(M/L)(1-M/L)} \ge 2\sqrt{(1/L)(1-1/L)} \ge \sqrt{2/L}$ (as $L \ge 2$), we obtain
\[
 \frac{|\sin(4m\theta)|}{4m\sin(2\theta)} \le \frac{1}{4(2\sqrt{L})\sqrt{2/L}} = \frac{1}{8\sqrt{2}} < \frac{1}{4},
\]
so every trial succeeds with probability at least $1/4$. Across $R_{\rm AM}(\eta) = \lceil \ln(1/\eta)/\ln(4/3)\rceil$ independent fresh trials, the false-negative probability is at most $(3/4)^{R_{\rm AM}(\eta)} \le \eta$. Every YES outcome requires classical verification of $F_{ij} = 1$, so false positives are impossible. Each trial uses at most $m - 1 < 4\sqrt{L}$ phase queries and $2$ classical verifications, giving $O(R_{\rm AM}(\eta)\sqrt{L})$ steps regardless of whether $I$ contains a marked index.
\end{proof}

\begin{lemma}[Recursive reporting step bound and adaptive false negatives]\label{lem:report}
Let $I_0$ be a power-of-two root interval containing $M$ marked indices, and suppose every potential node $v$ in the dyadic tree of $I_0$ is assigned a pre-allocated false-negative budget $\eta_v \in (0,1)$ with $\eta := \min_v \eta_v$. Then:
\begin{enumerate}
\item $\Report(I_0)$ executes at most $O\bigl(\log(2/\eta)\sqrt{|I_0|(M+1)}\bigr)$ steps.
\item The probability that any visited tree node suffers a false negative is at most $\sum_v \eta_v$.
\end{enumerate}
\end{lemma}

\begin{proof}
Because $\AM$ has no false positives, only intervals containing at least one marked index can return YES and expand their two children. If $M = 0$, only the root $I_0$ is visited, costing $O(R_{\rm AM}(\eta)\sqrt{|I_0|})$ steps. If $M \ge 1$, at depth $\ell \in \{0,\ldots,\log_2|I_0|\}$ at most $\min\{2^\ell, 2M\}$ nodes are visited (at most $M$ parents at depth $\ell-1$ contain marked indices), each of length $|I_0|/2^\ell$. By Lemma~\ref{lem:anymark}, the total step count is at most a constant multiple of
\[
 R_{\rm AM}(\eta) \sqrt{|I_0|} \sum_{\ell=0}^{\log_2|I_0|} \min\{2^\ell, 2M\} 2^{-\ell/2}.
\]
Splitting the geometric sum at $2^\ell \le 2M$ and $2^\ell > 2M$, both parts are $O(\sqrt{M})$. Combining $M=0$ and $M\ge 1$ yields $O(\log(2/\eta)\sqrt{|I_0|(M+1)})$ steps; false negatives can only prune subtrees and never increase the step count.

For the adaptive failure bound, let $A_v$ be the event that node $v$ is visited, $E_v$ the event that $\AM$ returns a false negative at $v$, and $\mathcal{H}_v$ the classical transcript prior to visiting $v$. Because $\AM$ uses fresh randomness and clean-boundary product states (Lemma~\ref{lem:clean}), $\Prb(E_v \mid \mathcal{H}_v, A_v) \le \eta_v$ whenever $A_v$ occurs. Taking expectations gives
\[
 \Prb(A_v \cap E_v) = \E\bigl[\ind_{A_v} \Prb(E_v \mid \mathcal{H}_v, A_v)\bigr] \le \eta_v.
\]
Summing over all potential tree nodes $v$ proves part~(2).
\end{proof}

\begin{proof}[Proof of Proposition~\ref{prop:report}]
Every potential dyadic tree on $[t]$ has $2t-1$ nodes. Across up to $\nu$ calls, there are at most $\nu n B (2t-1)$ potential nodes across all real query--block pairs. Setting $\eta_v$ as in~\eqref{eq:etav} and applying Lemma~\ref{lem:report}(2) gives total false-negative probability at most $\delta_S = \delta/8$, and Lemma~\ref{lem:anymark} rules out false positives.

We set the per-lane deterministic step cap for a block to the explicit layer-by-layer upper bound from Lemma~\ref{lem:report}(1) evaluated at $M = K_{\rm cap}$: that is, the sum over $\ell = 0,\ldots,\log_2 t$ of $\min\{2^\ell, 2K_{\rm cap}\}$ times the single-node step bound at length $t/2^\ell$, plus the empty-root cost. When $M_i \le s$ and $M_{ib} \le K_{\rm cap}$ for all $(i,b)$ and no visited node suffers a false negative, every marked index in $\Omega_i \cap \mathcal{B}_b$ is reached and verified at its unique leaf, no cap is exceeded, and Subroutine~4 outputs $\Omega_i$ exactly for every $i \in [n]$.

In synchronous batch execution of a query-batch/key-block group, each round executes at most one batched call to Subroutine~2 and at most $t$ classical verifications, costing $\wtO(th\poly(\beta_{\rm w}))$ work and $\wtO(h\poly(\beta_{\rm w}))$ quantum depth (since $\mathcal{R} = \wtO(1)$). The number of rounds per group is bounded by the per-lane step cap $O(\log(2/\eta_v)\sqrt{t(K_{\rm cap}+1)}) = \wtO(\sqrt{t(K_{\rm cap}+1)})$. Multiplying by the $B^2 = O(n^2/t^2)$ groups and adding the $O(ns\log(2n))$ index-writing cost establishes~\eqref{eq:searchcost}, since $s \le n$, $t \le n$, $N < 2n$, and $K_{\rm cap} \ge \min\{t, s, st/N\}$ imply $ns = O(n^2\sqrt{K_{\rm cap}+1}/\sqrt{t})$ in every case. Each lane's DFS stack stores at most $\log_2(2t)$ active intervals of $O(\log(2t))$ bits, using $O(\log^2(2t))$ classical bits per lane.
\end{proof}

\section[Finite-Precision Error]{Finite-Precision Output Error and Arithmetic Word Length}\label{app:numeric}

To bridge the exact statistical expressions~\eqref{eq:forward} and~\eqref{eq:backward} to the actual finite-precision arrays written by the host, we impose two deterministic arithmetic conditions on the working word length $\beta_{\rm w}$ for each valid input:
\begin{enumerate}
\item \emph{Forward rounding.} For every real row $i \in [n]$, evaluating~\eqref{eq:forward} in finite precision deviates from its exact real value by at most $\varepsilon_F R_i / 2$.
\item \emph{Backward rounding and selection.} Every finite-precision backward candidate $\widehat T_B^{(c)}$ lies within direct-sum Frobenius distance $e_c$ of the exact value $\widetilde T_B^{(c)}$ of~\eqref{eq:backward}; the candidate $\widehat T_B^{(\hat c)}$ selected by finite-precision median-distance minimization has true median distance (among the finite-precision candidates) exceeding the minimum by at most $\zeta$; and final write-back into the output arrays introduces error at most $e_w$, where
\begin{equation}\label{eq:round}
 3 e_c + \zeta + e_w \le \frac{\varepsilon_B A_* \norm{G}_F}{2}.
\end{equation}
\end{enumerate}
In particular, if each pairwise distance among the $H$ candidates is computed to accuracy $\zeta / 2$, choosing the candidate with smallest computed median distance satisfies the $\zeta$-optimality condition.

\begin{lemma}[Finite-precision perturbation bound]\label{lem:finite}
Suppose the two arithmetic conditions above hold.
\begin{enumerate}
\item If the exact evaluation of~\eqref{eq:forward} satisfies $\norm{\widehat Y_i^{\rm ex} - Y_i^\beta} \le \varepsilon_F R_i / 2$, then the finite-precision forward output $\widehat Y_i$ satisfies $\norm{\widehat Y_i - Y_i^\beta} \le \varepsilon_F R_i$.
\item If a strict majority ($> H/2$) of the exact backward candidates $\widetilde T_B^{(1)},\ldots,\widetilde T_B^{(H)}$ lie within distance $a$ of $T_B^\beta$, then the written finite-precision backward output $\widehat T_B$ satisfies
\[
 \norm{\widehat T_B - T_B^\beta}_{\oplus F} \le 3a + 3e_c + \zeta + e_w.
\]
\end{enumerate}
\end{lemma}

\begin{proof}
Part~(1) follows immediately from the triangle inequality. In implementation, dividing each selected weight $A_{ij}^F$ by $\max_k A_{ik}^F$ before averaging keeps the denominator within $[1, s]$ without altering the exact ratio; empty samples return $v_0$, and when $R_i = 0$ every admissible $V_j$ equals $v_0$, so both branches return $v_0$ exactly.

For part~(2), let $\mathcal{M} \subseteq [H]$ be the set of indices with $\norm{\widetilde T_B^{(c)} - T_B^\beta}_{\oplus F} \le a$, so $|\mathcal{M}| > H/2$. Every $c \in \mathcal{M}$ satisfies $\norm{\widehat T_B^{(c)} - T_B^\beta}_{\oplus F} \le a + e_c$, so any two $c, c' \in \mathcal{M}$ satisfy $\norm{\widehat T_B^{(c)} - \widehat T_B^{(c')}}_{\oplus F} \le 2(a + e_c)$. Because $|\mathcal{M}| > H/2$, every $c \in \mathcal{M}$ has median distance to all $H$ finite-precision candidates at most $2(a + e_c)$. Hence the selected candidate $\hat c$ has true median distance at most $2(a + e_c) + \zeta$, meaning at least half of all $H$ candidates lie within $2(a + e_c) + \zeta$ of $\widehat T_B^{(\hat c)}$. Since $|\mathcal{M}| > H/2$, this closed ball must intersect $\mathcal{M}$ at some index $c^* \in \mathcal{M}$. By the triangle inequality,
\[
 \norm{\widehat T_B^{(\hat c)} - T_B^\beta}_{\oplus F}
 \le \norm{\widehat T_B^{(\hat c)} - \widehat T_B^{(c^*)}}_{\oplus F}
   + \norm{\widehat T_B^{(c^*)} - T_B^\beta}_{\oplus F}
 \le 3(a + e_c) + \zeta.
\]
Adding the final write-back error $e_w$ completes the proof.
\end{proof}

\paragraph{Working word-length requirements.}
The input format specifies $\beta$-bit representations of inputs and finite weights $w_{ij}^\beta$. To support all intermediate steps without overflow on the good normalization event $\mathcal{G}_N$, $\beta_{\rm w}$ must accommodate: (i) exact representation of $Z_i^{(0)} = \frac{3}{2}\widehat Z_i$ and exact aligned integer products $u Z_i^{(0)}$ and $2^{b_H} a_\xi w_{ij}^\beta$ in Subroutine~2 (plus one extra bit or explicit flag for the upper threshold endpoint $2^{b_H}$); (ii) the normalization merge guard bits $O(\log(B/\rho + 2))$ from Appendix~\ref{app:normal}; (iii) the integer dynamic range of the reciprocal prefix products in~\eqref{eq:Rdef}; and (iv) fractional precision sufficient for the forward rounding bound and~\eqref{eq:round}. For item~(iii), on $\mathcal{G}_N$ every mass role has budget $a_\ell \ge 4$ and $\alpha_i \in [1/2,1]$: deterministically selected keys contribute total weight at most $\alpha_i$, and each remaining selected key contributes at most $1/a_\ell \le 1/4$, so $0 \le \widehat\alpha_{i,\ell} \le \alpha_i + n/4 \le 1 + n/4$. Each prefix product of at most $J-1$ factors $(1 - \widehat\alpha_{i,\ell}/2)$ therefore has magnitude at most $(1 + n/8)^{J-1}$, requiring $O(J\log(2n)) = O(\log(2n)\log(2n/\varepsilon_B))$ integer bits. If an abnormal normalization on $\mathcal{G}_N^c$ causes any intermediate value to exceed the allocated range of $\beta_{\rm w}$, the algorithm immediately terminates with $\FAIL$; on $\mathcal{G}_N$ this overflow branch is never triggered.

\section{Proof of Theorem~\ref{thm:accuracy}}\label{app:failure}

\begin{proof}[Proof of Theorem~\ref{thm:accuracy}]
Fix the parameter schedule~\eqref{eq:budgets}--\eqref{eq:allcaps} with statistical tolerances $\tilde\varepsilon_F := \varepsilon_F/2$ and $\tilde\varepsilon_B := \varepsilon_B/2$. Consider a virtual execution coupled to the same inputs and random bits in which~\eqref{eq:forward} and~\eqref{eq:backward} are evaluated exactly using the mathematically defined marked sets $\Omega_i$ determined by the realized normalizers $Z^{(0)}$ and hash seeds. Define six failure events across all up to $\nu$ invocations:
\begin{enumerate}
\item $E_N := \mathcal{G}_N^c$: in some invocation, Subroutine~3 fails the positivity/finiteness check or violates~\eqref{eq:normal} for some real row. By Proposition~\ref{prop:normal}, $\Prb(E_N) \le \delta_N = \delta/8$.
\item $E_C$: $\mathcal{G}_N$ holds, yet in some invocation some real row $i \in [n]$ satisfies $|\Omega_i| > s$. Conditioned on any realization in $\mathcal{G}_N$, Lemma~\ref{lem:counts} gives $\Prb(E_C \mid \mathcal{G}_N) \le \delta_C$, so $\Prb(E_C) \le \delta_C = \delta/8$.
\item $E_L$: $\mathcal{G}_N \setminus E_C$ holds, yet in some invocation bounded Fisher--Yates times out or some real row--block pair $(i,b)$ satisfies $M_{ib} > K_{\rm cap}$. Conditioned on any marked sets with $M_i \le s$, Lemma~\ref{lem:shuffle}(2) gives $\Prb(E_L) \le \delta_L = \delta/8$.
\item $E_S$: in some invocation, some visited node of Subroutine~4 suffers a false negative. By Proposition~\ref{prop:report}(1), $\Prb(E_S) \le \delta_S = \delta/8$.
\item $E_F$: $\mathcal{G}_N$ holds, yet in some invocation some real row $i \in [n]$ has exact forward error $\norm{\widehat Y_i^{\rm ex} - Y_i^\beta} > (\varepsilon_F/2) R_i$. Conditioned on $\mathcal{G}_N$, Proposition~\ref{prop:forward} with $\tilde\varepsilon_F = \varepsilon_F/2$ gives $\Prb(E_F) \le \delta_F = \delta/4$.
\item $E_B$: $\mathcal{G}_N$ holds, yet in some invocation at least half of the $H$ exact backward candidates lie outside the ball of radius $a := (\varepsilon_B/2) A_* \norm{G}_F / 3 = \varepsilon_B A_* \norm{G}_F / 6$ around $T_B^\beta$. By Assumption~(2) of Theorem~\ref{thm:accuracy}, conditioned on inputs, normalizers in $\mathcal{G}_N$, forward samples, and $G$, Proposition~\ref{prop:backward} with $\tilde\varepsilon_B = \varepsilon_B/2$ gives probability at most $(7/16)^{H/2} \le \delta/(4\nu)$ per invocation; integrating over the conditioning history and taking a union bound over up to $\nu$ invocations yields $\Prb(E_B) \le \delta_B = \delta/4$.
\end{enumerate}

Let $E_{\rm bad} := E_N \cup E_C \cup E_L \cup E_S \cup E_F \cup E_B$. By the union bound,
\[
 \Prb(E_{\rm bad}) \le \delta_N + \delta_C + \delta_L + \delta_S + \delta_F + \delta_B = \delta.
\]
On the complement $E_{\rm bad}^c$, in every invocation:
\begin{itemize}
\item Subroutine~3 succeeds and satisfies~\eqref{eq:normal} for all real rows, so no division by zero or arithmetic overflow occurs (Appendix~\ref{app:numeric});
\item $M_i \le s$ and $M_{ib} \le K_{\rm cap}$ hold for all real rows and blocks, Fisher--Yates completes without timeout, and no visited node suffers a false negative, so by Proposition~\ref{prop:report}(2) Subroutine~4 terminates without $\FAIL$ and returns $\Omega_i$ exactly for every real row $i \in [n]$;
\item recomputing~\eqref{eq:pps} classically on $\Omega_i$ with the saved seeds recovers the exact HT weights $A_{ij}^\xi$ for every role, so the actual finite-precision outputs match the rounded evaluations of the coupled virtual estimators;
\item by Lemma~\ref{lem:finite}(1), every real row satisfies $\norm{\widehat Y_i - Y_i^\beta} \le \varepsilon_F R_i$; and
\item since a strict majority of exact backward candidates lie within radius $a = \varepsilon_B A_* \norm{G}_F / 6$ of $T_B^\beta$, Lemma~\ref{lem:finite}(2) and~\eqref{eq:round} guarantee
\[
 \norm{\widehat T_B - T_B^\beta}_{\oplus F}
 \le 3a + 3e_c + \zeta + e_w
 \le \frac{\varepsilon_B A_* \norm{G}_F}{2} + \frac{\varepsilon_B A_* \norm{G}_F}{2}
 = \varepsilon_B A_* \norm{G}_F.
\]
\end{itemize}
Finally, substituting $\tilde\varepsilon_F = \varepsilon_F/2$ and $\tilde\varepsilon_B = \varepsilon_B/2$ into~\eqref{eq:sorder} yields~\eqref{eq:sorder_main}, and the stage-by-stage resource accounting of Section~\ref{sec:theorems} establishes~\eqref{eq:workexplicit}, \eqref{eq:depthexplicit}, and the quantum and classical space bounds.
\end{proof}

\end{document}